\documentclass[10pt,twocolumn,letterpaper]{article}

\usepackage[pagenumbers]{cvpr}

\usepackage{multirow}

\usepackage{xcolor}
\definecolor{pageGeneration}{HTML}{1C636B}
\definecolor{pageReconstruction}{HTML}{608451}
\definecolor{pageEditing}{HTML}{C55A3B}
\definecolor{pageSimulation}{HTML}{C17F36}

\usepackage{pifont}
\usepackage{microtype}

\definecolor{cvprblue}{rgb}{0.21,0.49,0.74}
\usepackage[pagebackref,breaklinks,colorlinks,allcolors=cvprblue]{hyperref}

\def\confName{CVPR}
\def\confYear{2027}

\title{Bridging Scene Generation and Reconstruction through Anchor-Guided Correspondences}

\author{
Jinshen Zhang$^{1}$\quad
Tianhao Zhao$^{1}$\quad
Hang Long$^{1}$\quad
Huipeng Guo$^{1}$\quad
Wenbing Li$^{1,2}$\\
Qi Zhang$^{3}$\quad
Zikai Song$^{1}$\quad
Kaicheng Yu$^{4}$\quad
Yuteng Ye\thanks{Corresponding author.}\hspace{0.3em}\quad
Wei Yang$^{1}$\\[0.6em]
{\normalsize $^{1}$Huazhong University of Science and Technology\quad
$^{2}$Ant Group\quad
$^{3}$vivo Mobile Communication Co., Ltd.}\\
{\normalsize $^{4}$Westlake University}
}

\let\oldtwocolumn\twocolumn
\renewcommand{\twocolumn}[1][]{%
    \oldtwocolumn[{%
        #1
        \begin{center}
            \includegraphics[width=\linewidth]
                {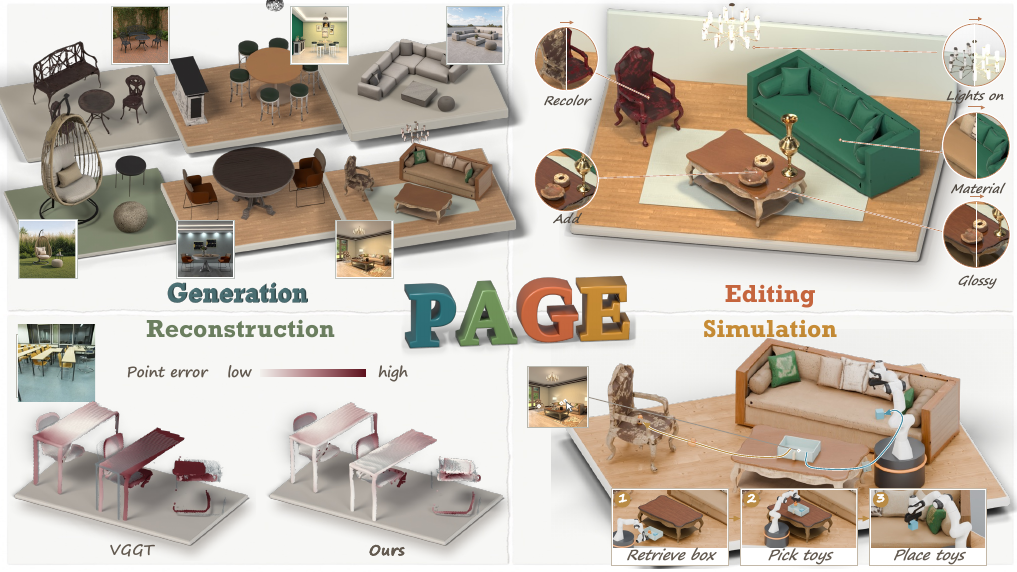}

            \captionof{figure}{
                We propose \textbf{PAGE} (Perception-Anchored Generation)
                to bridge scene generation and reconstruction through 3D anchors.
                From a single image, it generates complete indoor and outdoor scenes
                (\textcolor{pageGeneration}{\emph{Generation}}),
                and predicts reconstructed point maps with lower error
                than the original VGGT
                (\textcolor{pageReconstruction}{\emph{Reconstruction}}).
                The application supports object-level editing
                of appearance, materials, and lighting
                (\textcolor{pageEditing}{\emph{Editing}})
                and robotic manipulation in physical simulation
                (\textcolor{pageSimulation}{\emph{Simulation}}).
            }
            \label{fig:teaser}
        \end{center}
    }]%
}

\begin{document}
\setcounter{footnote}{1}
\maketitle
\AddToShipoutPicture*{\AtTextLowerLeft{\put(0,\LenToUnit{-\footskip}){\normalfont\small Under Review}}}
\let\twocolumn\oldtwocolumn

\begin{abstract}
Recovering a 3D scene from a single image requires both faithful reconstruction of visible surfaces and plausible synthesis of occluded regions. However,
coupling reconstruction with 3D generation is hindered by a coordinate mismatch between camera-centric and canonical object spaces. We present \textbf{PAGE (Perception-Anchored Generation)}, a unified framework that bridges these two paradigms via continuous 3D spatial anchors. Using image patches as a shared reference, Patch Anchoring predicts 3D anchors that localize reconstruction features within the generator's frame. Anchor-Field Cross-Attention then conditions synthesis on these anchored features using spatial attention biases derived from anchor voxel distances. Explicit geometric supervision constrains both anchor positions and patch--voxel correspondences; crucially, this differentiable spatial coupling enables generative objectives to supervise the reconstruction backbone, imparting holistic structural priors that complement visible surface supervision. On 3D-FRONT, PAGE surpasses prior methods in geometry and appearance, generalizes to real-world scenes, and improves reconstruction accuracy over VGGT across diverse datasets. The learned correspondences further enable 3D instance segmentation, appearance and material editing, and physical simulation.
\end{abstract}

\section{Introduction}
\label{sec:intro}

High-quality 3D scene assets are foundational to digital content creation, immersive interaction, and simulation for embodied intelligence.
Recovering such assets from a single image requires faithfully preserving visible geometry and spatial layout while plausibly completing occluded structures. Yet, observation driven recovery and unseen completion pursue fundamentally different objectives, leaving no single model able to solve both effectively.
Instead, feed-forward reconstruction and 3D generation offer complementary capabilities: reconstruction provides dense, image-aligned geometric evidence for visible surfaces, whereas generation supplies structural priors over unobserved scene regions.

Bridging the two paradigms has proven effective for single-object recovery, where reconstruction features or estimated geometry directly constrain 3D synthesis~\cite{chang2026reconviagen,huang2026recgen3d}.
Adapting this strategy to full scenes, however, requires modeling the coupled geometry, semantics, and spatial relationships of multiple objects.
An established approach is to decompose scenes via 2D instance masks or 3D layouts, using reconstruction cues to generate and place individual objects~\cite{yao2025cast, huang2025midi, meng2026scenegen,shi2026scenemaker,siddiqui2026shaper,tian2026sceneregen} while leveraging scene context to coordinate synthesis~\cite{meng2026scenegen,ling2026i_scene}.
Despite this progress, decomposed pipelines rely heavily on per-object generative priors while underutilizing dense geometric guidance from the input view; under occlusion, upstream errors in segmentation or localization propagate directly into distorted geometry and misaligned scene layouts~\cite{zhao2025depr}.

To avoid error-prone decomposition, a second line of work~\cite{xia2026pointsto3d,schmid2026genrecon,chen2025trellisworld} adopts a holistic scene representation that encodes the geometry and spatial layout jointly, and relies on synchronized generation branches ~\cite{lin2025partcrafter}.
While this enables generative priors to synthesize coherent complete scenes, a holistic representation alone does not establish explicit spatial correspondences between 2D image regions and local 3D structures.
Without explicit geometric grounding, implicit feature association becomes ambiguous across repeated structures, such as the legs of identical chairs.
Even incorporating instance identity only distinguishes separate objects, leaving fine-grained view evidence weakly grounded.
Beyond how view cues condition synthesis, existing scene pipelines restrict information flow to a single direction, i.e., from reconstruction to generation~\cite{meng2026scenegen,yin20263d_fixer,chang2026reconviagen}.
Yet single-image reconstruction lacks multi-view constraints and suffers from inherent depth ambiguity and occlusion, limiting the completeness and accuracy of its estimated geometry~\cite{eigen2014depth,wang2025moge}.
This limitation raises a natural question: can generative priors over complete scenes, in turn, guide reconstruction models toward more reliable geometric representations?
Recent works such as Mix3R~\cite{lin2026mix3r} and UniForge3D~\cite{chen2026uniforge3d} demonstrate this bidirectional potential through feature exchange and geometric alignment in sparse-view object recovery~\cite{lin2026mix3r,chen2026uniforge3d}.
Realizing such bidirectional synergy for single-image scenes, however, faces a fundamental coordinate mismatch~\cite{tian2026sceneregen}.
Feed-forward reconstruction predicts visible geometry in camera coordinates, whereas holistic 3D generators operate in a normalized canonical scene frame defined by the complete scene extent, including unobserved regions.
Because unobserved scene bounds are unknown from a single view and monocular geometry is inherently ambiguous, camera-space predictions do not directly align with the generator's canonical grid, impeding localized feature alignment and joint optimization.

To bridge this gap, our key observation is that reconstruction features are natively indexed by 2D image patches, while generator voxel tokens reside at known 3D coordinates.
Using image patches as a shared reference, we predict continuous 3D anchors directly in the generator's canonical frame, where each anchor localizes the visible surface region depicted by its patch.
These anchors establish an explicit, differentiable 2D to 3D geometric interface across coordinate frames.
Building on this insight, we present \textbf{PAGE} (\textbf{P}erception-\textbf{A}nchored \textbf{Ge}neration), a unified framework that couples feed-forward reconstruction  with holistic scene generation via geometrically supervised anchor correspondences.
Specifically, Patch Anchoring maps image-aligned reconstruction features into the generator's canonical frame, while Anchor-Field Cross-Attention conditions scene synthesis on these features using spatial attention biases derived from anchor--voxel distances.
Explicit geometric supervision constrains both anchor positions and patch--voxel correspondences; crucially, this differentiable spatial coupling allows complete scene generative objectives to backpropagate into the reconstruction backbone, imparting holistic structural priors that complement visible surface supervision.

In our experiment, PAGE achieves state-of-the-art geometric accuracy and improved appearance fidelity on 3D-FRONT and generalizes to real-world scenes.
Joint training also improves point-map accuracy over the original VGGT on both in-domain and out-of-domain datasets.
The learned anchor correspondences further enable 3D instance segmentation, appearance and material editing, and physical simulation. The above demonstrations are shown in \cref{fig:teaser}.

Our contributions are summarized as follows:
\begin{itemize}
    \item \textbf{PAGE}, a framework bridges feed-forward reconstruction and scene generation through geometrically supervised 3D anchors.
    \item \textbf{Patch Anchoring and Anchor-Field Cross-Attention}, use image patches as a shared reference to locate reconstruction evidence in the generator's frame and establish differentiable patch--voxel correspondences.
    \item PAGE achieves state-of-the-art geometric accuracy on 3D-FRONT, generalizes to real-world scenes, improves VGGT's point-map accuracy in and out of domain, and supports instance segmentation, editing, and physical simulation.
\end{itemize}

\section{Related Work}
\label{sec:related}

\noindent{\textbf{Single-Image 3D Scene Generation.}}
Early methods recover scenes by detecting objects, estimating layouts, and reconstructing or retrieving individual shapes~\cite{nie2020total3d,liu2022instpifu,chen2024ssr,kuo2020mask2cad,kuo2021patch2cad,gumeli2022roca,gao2024diffcad}, with shape coverage constrained by their training data or CAD libraries.
Native 3D generators~\cite{zhang2024clay,xiang2024trellis,xiang2026trellis2,zhao2025hunyuan3d,wu2026direct3ds2,zhao2026lato,long2026lato2} provide richer priors over complete shapes.
One family of scene methods crops every object from the image, generates it separately, and places it by estimating its pose and scale~\cite{ardelean2025gen3dsr,yao2025cast,chen2026sam3d,shi2026scenemaker,kim2026sceneconductor,tian2026sceneregen}.
Another generates objects jointly and models their relations through cross-instance attention, scene-level conditioning, or patch-to-part assignment~\cite{huang2025midi,lin2025partcrafter,meng2026scenegen,ling2026i_scene,wang2026scenetransporter}.
In both families, contacts and relative placement are resolved by a separate layout step or by communication between object latents, and errors in individual shapes, scales, or poses can affect scene consistency.
Holistic methods model the whole scene in a shared spatial representation, conditioned on visible point clouds or multi-view features~\cite{xia2026pointsto3d,schmid2026genrecon} or built on object generators through training-free composition or hierarchical refinement~\cite{chen2025trellisworld,zang2026hive3d}.
Concurrent work jointly generates objects and their environment~\cite{luo2026distscene} or uses pixel-aligned canonical coordinates for object placement~\cite{sun2026mira}.
Image--3D associations further support local understanding and manipulation: masks and features are projected onto reconstructed geometry through known cameras~\cite{cen2023sa3d,peng2023openscene,zhou2024feature}, semantics are lifted using predicted occupancy~\cite{chu2023buol}, and geometry is segmented from prompts~\cite{zhou2024pointsam}.
Generative attention provides image--voxel associations~\cite{jin2025fuse3d,zang2026hive3d}, which CAMEO supervises with geometric correspondences~\cite{kwon2025cameo}.
PAGE instead predicts continuous 3D anchors for image patches in the generator's frame, which guide local attention in holistic generation and lift 2D labels onto complete scenes, including unobserved surfaces.

\noindent{\textbf{Joint Reconstruction and Generation.}}
Generation and reconstruction are combined in two directions: synthesized views supplement observations for reconstruction~\cite{long2024wonder3d,gao2024cat3d,wu2024reconfusion}, while reconstruction features~\cite{chang2026reconviagen}, visible points~\cite{xia2026pointsto3d,yin20263d_fixer}, and lifted multi-view features~\cite{schmid2026genrecon} condition 3D generation.
To relate image tokens to 3D positions, existing methods encode camera rays~\cite{liu2022petr,miyato2024gta}, sample or lift image features through camera projection~\cite{yu2021pixelnerf,li2026pixal3d}, predict correspondences for pose recovery~\cite{huang2026cupid}, or render token positions from given geometry~\cite{fang2026viaformer}.
Recent frameworks integrate reconstruction and generation more closely.
RecGen3D aligns the two models in a shared canonical space~\cite{huang2026recgen3d}.
Mix3R and the concurrent UniForge3D jointly model both branches for sparse-view object recovery~\cite{lin2026mix3r,chen2026uniforge3d}.
Gen3R couples reconstruction latents with video diffusion for scene generation~\cite{huang2026gen3r}.
PAGE targets single-image, multi-object scenes: through differentiable anchor correspondences, reconstruction features guide generation, and the objectives of both tasks jointly train the reconstruction backbone.

\section{Method}
\label{sec:method}

Given a single image $I$ and object masks $M$, PAGE aims to jointly generate and reconstruct the complete 3D scene.
To achieve this joint goal, PAGE relates the image patches $p$ of a feed-forward reconstruction model to the voxel tokens $q$ of a 3D generator through continuous 3D \emph{anchors}.
The anchor $\mathbf{X}_p \in \mathbb{R}^{3}$ represents the location of the surface region depicted by patch $p$, expressed in the generator's coordinate frame.

\begin{figure*}[htbp]
    \centering
    \includegraphics[width=1.0\linewidth]{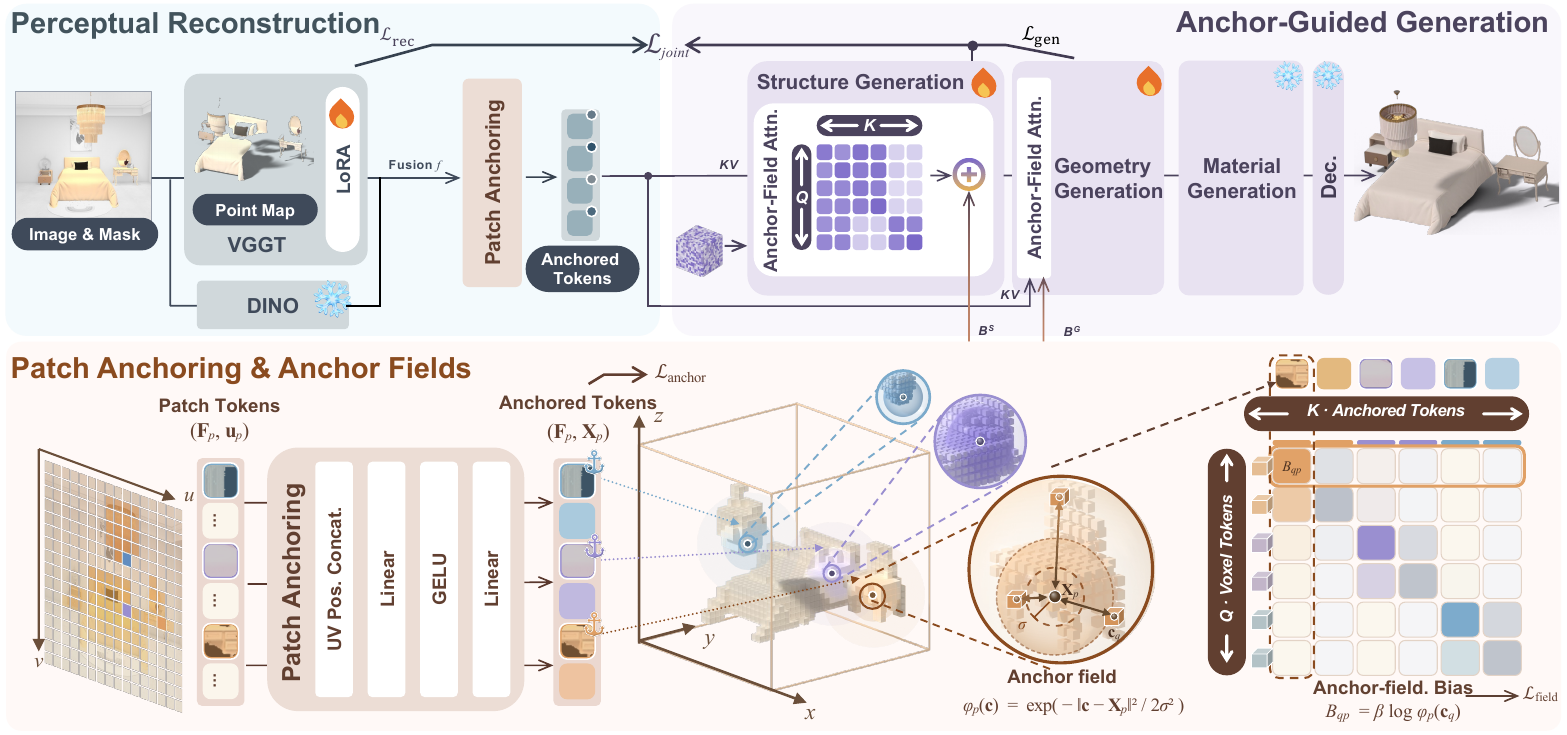}
    \caption{
    Overview of PAGE, which jointly learns perceptual reconstruction and anchor-guided generation.
    \emph{Perceptual Reconstruction:} VGGT and DINO features are fused on a shared patch grid and anchored in the generator's frame through Patch Anchoring.
    \emph{Anchor-Guided Generation:} the structure and geometry stages attend to anchored tokens through Anchor-Field Cross-Attention; the frozen material stage and decoders produce the textured scene.
    \emph{Patch Anchoring \& Anchor Fields} connect reconstruction and generation: the anchor head predicts the anchor $\mathbf X_p$ of each patch token in the scene frame, and the Gaussian anchor field around it gives the attention bias $B_{qp}$ at every voxel center $\mathbf c_q$.
    }
    \label{fig:pipeline}
\end{figure*}

The framework of PAGE is shown in \cref{fig:pipeline}: \emph{perceptual reconstruction} uses image patches as a shared reference and locates reconstruction features in the generator's frame through Patch Anchoring (\cref{sec:perception}).
\emph{Anchor-guided generation} then conditions the generator on the resulting anchored tokens through Anchor-Field Cross-Attention (\cref{sec:fields}).
Through the anchor correspondences, the generation objective in turn supervises the reconstruction model, so that the two tasks are learned jointly (\cref{sec:adaptation}).

\noindent{\textbf{TRELLIS.2.}}
Our generative model is built on TRELLIS.2~\cite{xiang2026trellis2}, a native 3D generator for single objects.
Its structure stage (S) generates the sparse structure, on which its geometry stage (G) generates the geometry.
Both stages are flow transformers operating on \emph{voxel tokens}, with known centers in a unit cube.
Each stage $s\in\{\mathrm{S},\mathrm{G}\}$ is trained with a flow-matching objective $\mathcal L_{\mathrm{FM}}^{s}$ and conditioned on DINOv3~\cite{simeoni2025dinov3} patch features $\mathbf F_d$ through cross-attention.
Each attention head uses learned linear projections to map voxel tokens to queries $\mathbf Q$ and $\mathbf F_d$ to keys $\mathbf K$ and values.
It aggregates the values using attention weights by:
\begin{equation}
\mathbf A=\operatorname{softmax}\!\big(\mathbf Q\mathbf K^{\top}/\sqrt{d}\big)
\label{eq:base_attn}
\end{equation}
where $d$ denotes the head dimension.

\noindent{\textbf{VGGT.}}
Our reconstruction backbone uses feed-forward VGGT~\cite{wang2025vggt} for geometric perception.
Its encoder produces per-patch reconstruction features $\mathbf F_v$, from which a point head regresses a point map of the visible surface in the camera frame.

\noindent{\textbf{Our base generator.}}
\label{sec:prelim}
We apply TRELLIS.2 to whole scenes, generating all objects jointly in a single latent.
We define the \emph{scene frame} by translating and scaling the complete scene from the input camera frame to fit the unit cube, without rotation.
We fuse $\mathbf F_d$ and $\mathbf F_v$ into $\mathbf F_r$ as defined in \cref{sec:perception}, and use it to condition the cross-attention in \cref{eq:base_attn}.
We initialize both stages from pretrained TRELLIS.2 weights and train their fusion networks and cross-attention low-rank adapters~\cite{hu2021lora} with $\mathcal L_{\mathrm{FM}}^{s}$, yielding the \emph{base generator}.

\subsection{Perceptual Reconstruction}
\label{sec:perception}

Existing methods condition 3D generation on reconstruction features~\cite{chang2026reconviagen,meng2026scenegen}, using feature-based cross-attention as in native 3D generators~\cite{xiang2024trellis,wu2026direct3ds2}.
However, reconstruction predicts visible geometry in the camera frame, whereas the generator's scene frame defines its origin and scale from the complete scene, including unobserved geometry. We bridge this coordinate gap with \emph{Patch Anchoring}, which uses image patches as a shared local reference to align the reconstructed geometry with the generator's scene frame.

\noindent{\textbf{Feature Alignment: Reconstruction to Patches.}}
On a shared image patch grid, we align reconstruction features $\mathbf F_v$ and visual features $\mathbf F_d$.
A lightweight fusion network $f$ for each generator stage combines the corresponding reconstruction and appearance cues as $\mathbf F_r=f([\mathbf F_d;\mathbf F_v])$, where $[\cdot;\cdot]$ denotes channel-wise concatenation.
For each patch $p$, the corresponding feature $\mathbf F_p$ in $\mathbf F_r$ and normalized image coordinate $\mathbf u_p$ form a \emph{patch token} $(\mathbf F_p,\mathbf u_p)$.
These tokens associate reconstruction and appearance cues with explicit image locations, providing a shared reference for anchor prediction in the scene frame.

\noindent{\textbf{Patch Anchoring: Patches to the Scene Frame.}}
Each generator stage uses a lightweight MLP as its \emph{anchor head} $g$ to predict an anchor from each patch token:
\begin{equation}
\mathbf X_p=g\big(\mathbf F_p,\mathbf u_p\big).
\label{eq:anchor}
\end{equation}
The coordinate $\mathbf u_p$ specifies the patch's image location, while $\mathbf F_p$ provides geometric cues and scene context for predicting the patch's anchor.
We pair each patch feature with its predicted 3D location to form an \emph{anchored token}, denoted by $(\mathbf F_p,\mathbf X_p)$.
These tokens locate reconstruction features in the same coordinate frame as the generator's voxel tokens, bridging the coordinate gap between reconstruction and generation.

For each patch, we average its visible ground-truth surface points in the scene frame to obtain the \emph{ground-truth anchor} $\mathbf X_p^{*}$.
The \emph{anchor loss} is denoted as:
\begin{equation}
\mathcal{L}_{\mathrm{anchor}}
=
\operatorname{SmoothL1}\!\left(\mathbf{X}_p,\mathbf{X}_p^{*}\right)
\end{equation}
where SmoothL1 is averaged over foreground patches with instance-balanced weights.
In \cref{sec:fields}, anchor fields connect the predicted anchors to discrete voxel queries for generation.

\subsection{Anchor-Guided Generation}
\label{sec:fields}

Although Patch Anchoring bridges the coordinate gap between reconstruction and generation, the predicted anchors need to be further connected to the voxel grid for information transfer. However, anchors are continuous 3D locations associated with visible image patches, whereas voxel tokens lie on a discrete grid covering the complete scene. We first define a soft spatial distance to connect continuous coordinates with the discrete voxel grid. We then define a field around each anchor, termed the \emph{anchor field}, which uses this distance to associate the anchor with surrounding voxels, including those in unobserved regions. Finally, we use this distance to constrain the associations in attention, termed \emph{Anchor-Field Cross-Attention}.

\noindent{\textbf{Anchor-Field Cross-Attention.}}
Each anchored token provides both feature content $\mathbf F_p$ and a 3D location $\mathbf X_p$ for conditioning generation.
For each patch $p$, we define an isotropic Gaussian field centered at $\mathbf X_p$ and convert its value at voxel center $\mathbf c_q$ into an attention bias:
\begin{equation}
\begin{aligned}
\varphi_p(\mathbf c)
&=\exp\!\left(-\frac{\|\mathbf c-\mathbf X_p\|_2^2}{2\sigma^2}\right),\\
B_{qp}&=\beta\log\varphi_p(\mathbf c_q),
\end{aligned}
\label{eq:field}
\end{equation}
where $\mathbf c$ is a location in the scene frame, $\sigma$ is set to the voxel size of the structure stage, and the weight $\beta\ge0$ sets the strength of the bias.
These fields vary smoothly with anchor positions, providing soft spatial guidance that accommodates prediction errors.
The bias is added to the attention logits in every head:
\begin{equation}
\begin{aligned}
\ell_{qp}
&=\underbrace{\mathbf q_q^{\top}\mathbf k_p/\sqrt d}_{\text{content}}
+\underbrace{B_{qp}}_{\text{location}},\\
A_{qp}&=\operatorname{softmax}_p(\ell_{qp}),
\end{aligned}
\label{eq:anchored_attn}
\end{equation}
where $\mathbf q_q$ and $\mathbf k_p$ are the query and key vectors of voxel token $q$ and patch $p$, respectively.
The content term measures feature compatibility, while the location term favors reconstruction features anchored near each voxel.
The bias changes only the attention weights, while the values remain unchanged.
Near observed surfaces, this spatial guidance distinguishes similar-looking patches.
In unobserved regions, the soft associations provide image context for completion with the generative prior.
We apply Anchor-Field Cross-Attention in a few evenly spaced blocks of both stages, using reconstruction evidence to guide scene layout in the structure stage and local shape in the geometry stage.

\noindent{\textbf{Geometric correspondence supervision.}}
Since attention also depends on feature content, we supervise it in addition to anchor positions.
Each ground-truth anchor $\mathbf X_p^{*}$ contributes trilinear weights to its neighboring voxel tokens.
Let $\mathcal Q$ denote the set of voxel tokens receiving nonzero weight; for each $q\in\mathcal Q$, normalizing these weights over patches yields the target distribution $T_{qp}$.
The \emph{field loss} is the cross-entropy between this target and the attention:
\begin{equation}
\mathcal L_{\mathrm{field}}
=-\frac{1}{|\mathcal B|\,|\mathcal Q|}
\sum_{b\in\mathcal B}\sum_{q\in\mathcal Q}\sum_p
T_{qp}\log\bar A_{qp}^{(b)},
\label{eq:field_loss}
\end{equation}
where $\mathcal B$ is the set of supervised blocks and $\bar A_{qp}^{(b)}$ is the attention of block $b$ averaged over heads.

\subsection{Joint Reconstruction and Generation}
\label{sec:adaptation}

Since we transport reconstructed geometry into the generation branch via anchor-guided correspondences, the generation objectives can, in turn, supervise the reconstruction backbone through these differentiable correspondences. Therefore, we can establish bidirectional correspondences and information propagation between the two tasks.

\noindent{\textbf{Reconstruction-to-generation.}}
Reconstruction and visual features provide geometric and appearance cues, while anchor correspondences guide their aggregation at corresponding 3D locations.
We augment the base generator with anchor heads and Anchor-Field Cross-Attention.
With the reconstruction backbone frozen, we train the fusion networks, anchor heads, and cross-attention adapters.
For each generator stage $s$, we use the generation objective
\begin{equation}
\mathcal L_{\mathrm{gen}}^{s}
=
\mathcal L_{\mathrm{FM}}^{s}
+\lambda_a\mathcal L_{\mathrm{anchor}}^{s}
+\lambda_f\mathcal L_{\mathrm{field}}^{s}.
\end{equation}
The three terms supervise complete scene generation, anchor localization, and patch--voxel correspondence, respectively.

\noindent{\textbf{Generation-to-reconstruction.}}
Scene generation provides supervision over complete structures, while the correspondence objectives constrain local geometric alignment.
We then optimize low-rank adapters~\cite{hu2021lora} with parameters $\psi$ in the reconstruction encoder's attention layers, keeping all other modules frozen.
The joint objective combines both generator stages' objectives with the visible-surface reconstruction loss $\mathcal L_{\mathrm{rec}}$:
\begin{equation}
\mathcal L_{\mathrm{joint}}
=
\sum_{s\in\{\mathrm{S},\mathrm{G}\}}
\mathcal L_{\mathrm{gen}}^{s}
+\lambda_r\mathcal L_{\mathrm{rec}}.
\label{eq:stage2}
\end{equation}
The frozen point head predicts a point map from the updated reconstruction features.
After scale normalization in the camera frame, $\mathcal L_{\mathrm{rec}}$ averages the Euclidean distance between predicted and ground-truth points over foreground pixels.

With the generator's parameters fixed, gradients from the flow-matching objectives reach the reconstruction backbone through two conditioning paths.
One passes through the fused features that supply attention keys and values; the other passes through the anchors that determine the attention bias.
This feedback includes contributions from unobserved regions, allowing complete scene generation to complement visible-surface reconstruction supervision.

\noindent{\textbf{Inference and label lifting.}}
At inference, the reconstruction backbone provides features for both point-map prediction and scene generation in one forward pass.
The two generator stages are sampled as in TRELLIS.2 with Anchor-Field Cross-Attention.
During generation, geometry-stage attention maps the input image's 2D instance masks onto the complete scene, producing individual 3D instance labels.

\section{Experiments}
\label{sec:experiments}

\begin{figure*}[t]
    \centering
    \includegraphics[width=\textwidth]
        {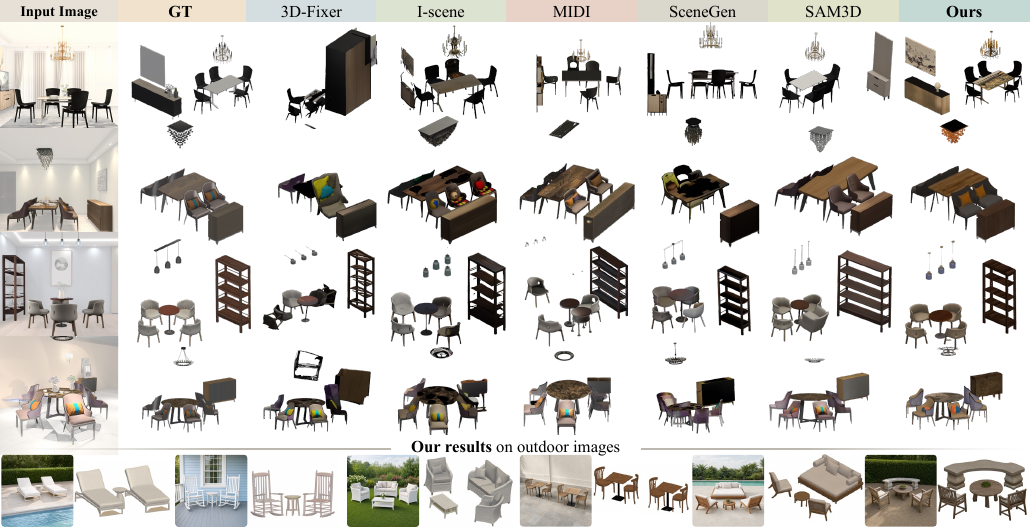}
    \caption{
\textbf{Qualitative results.}
Top: comparisons on 3D-FRONT.
Bottom: our method on outdoor images.
}
    \label{fig:qual_res}
\end{figure*}

\begin{table*}[t]
    \centering
    \caption{
        \textbf{Quantitative comparison of single-image scene generation} on 3D-FRONT.
    }
    \label{tab:scene_generation_3dfront}
    \small
    \setlength{\tabcolsep}{3pt}
    \renewcommand{\arraystretch}{0.9}
    \begin{tabular*}{\textwidth}{@{\extracolsep{\fill}}lccccccccc@{}}
        \toprule
        \multirow{2}{*}{Method}
        & \multicolumn{5}{c}{Geometry}
        & \multicolumn{4}{c}{Appearance} \\
        \cmidrule(lr){2-6} \cmidrule(lr){7-10}
        & CD-S$\downarrow$ & F-Score-S$\uparrow$
        & CD-O$\downarrow$ & F-Score-O$\uparrow$ & IoU-B$\uparrow$
        & PSNR$\uparrow$ & SSIM$\uparrow$
        & LPIPS$\downarrow$ & DINO-S$\uparrow$ \\
        \midrule
        MIDI     & 0.0317 & 31.09 & 0.4847 & 18.46 & 0.2931 & 12.11 & 0.8027 & 0.2612 & 0.762 \\
        SceneGen & 0.0202 & 42.34 & 0.2182 & 27.63 & 0.4549 & 12.55 & 0.8149 & 0.2398 & 0.851 \\
        3D-Fixer & 0.0213 & 45.33 & 0.2032 & 30.05 & 0.4371 & 13.24 & 0.8244 & 0.2218 & 0.782 \\
        I-Scene  & 0.0221 & 41.28 & 0.2647 & 28.71 & 0.4525 & 12.68 & 0.8128 & 0.2408 & 0.841 \\
        SAM~3D   & \underline{0.0169} & \underline{49.80} & \underline{0.1828} & \underline{34.91} & \underline{0.5061} & \underline{13.53} & \underline{0.8282} & \underline{0.2142} & \textbf{0.897} \\
        \textbf{Ours} & \textbf{0.0115} & \textbf{64.43} & \textbf{0.0757} & \textbf{44.99} & \textbf{0.6208} & \textbf{14.21} & \textbf{0.8300} & \textbf{0.1984} & \underline{0.858} \\
        \bottomrule
    \end{tabular*}
\end{table*}

\subsection{Experimental Setup}
\label{sec:setup}

\noindent{\textbf{Datasets.}}
We train and evaluate on 3D-FRONT~\cite{fu20213dfront,fu20213dfuture}.
Following MIDI~\cite{huang2025midi} and SceneGen~\cite{meng2026scenegen}, we filter out scenes with incomplete annotations or interpenetrating objects, yielding 9.4K training and 3.3K test scenes (\cref{sec:supp_dataset}).
We further evaluate scene generation on real-world images from ScanNet++~\cite{yeshwanth2023scannet++} and MetaScenes~\cite{yu2025metascenes}, and reconstruction on NYUv2~\cite{silberman2012indoor}, ARKitScenes~\cite{baruch2021arkitscenes}, and Hypersim~\cite{roberts2021hypersim}.

\noindent{\textbf{Evaluation Metrics.}}
We evaluate both generation and reconstruction performance.
For geometric generation quality, we follow SceneGen~\cite{meng2026scenegen}
and align each predicted scene to the ground truth
following I-Scene~\cite{ling2026i_scene}.
We assess geometric consistency using Chamfer Distance (CD)
and F-Score at both the scene and object levels,
and use bounding-box IoU (IoU-B) to measure spatial overlap.
For appearance quality, we compare renderings from the input viewpoint
with the input image using PSNR, SSIM~\cite{wang2004ssim},
LPIPS~\cite{zhang2018pips},
and DINOv2~\cite{oquab2023dinov2} feature similarity (DINO-S).
For reconstruction, we compare predicted point maps with the ground truth
after per-image scale alignment, using point-wise L2 error (Point L2),
Chamfer Distance (CD), F-Score, and surface coverage (Cov.).
Details are provided in the supplementary material.

\noindent{\textbf{Baselines.}}
We compare with five single-image scene generation methods, MIDI~\cite{huang2025midi}, SceneGen~\cite{meng2026scenegen}, I-Scene~\cite{ling2026i_scene}, 3D-Fixer~\cite{yin20263d_fixer}, and SAM~3D~\cite{chen2026sam3d}, using their released models and default settings on the same inputs; the untextured MIDI outputs are textured with MV-Adapter~\cite{huang2025mvadpter}.

\noindent{\textbf{Implementation Details.}}
PAGE is built on TRELLIS.2 and VGGT, using $\sigma=1/16$ and $\beta=0.25$ for anchor fields and $(\lambda_a,\lambda_f,\lambda_r)=(1,0.01,0.88)$ for loss weights.
All models are trained on 8 NVIDIA RTX 4090 GPUs using AdamW with zero weight decay and learning rates of $10^{-4}$ for anchor heads and $10^{-5}$ for other parameters.
During inference, we use 12 sampling steps and a classifier-free guidance scale of 7.5.

\subsection{Single-Image Scene Generation}
\label{sec:scene_recon}

\noindent{\textbf{Qualitative and Quantitative Comparison.}} The qualitative and quantitative results on 3D-FRONT are presented in \cref{fig:qual_res} and \cref{tab:scene_generation_3dfront}, respectively.
In \cref{fig:qual_res}, we compare the generated scenes from three perspectives.
(i) \textbf{Object geometry and appearance.} The baselines distort individual objects or their textures, \eg, the chandeliers of 3D-Fixer, I-Scene, and MIDI in row 2 are flattened, and the chairs of 3D-Fixer and I-Scene carry incorrect textures.
(ii) \textbf{Spatial relations.} The relative scales and poses of the objects are inconsistent, \eg, SAM~3D generates an oversized shelf in row 3, and 3D-Fixer generates two toppled chairs.
(iii) \textbf{Scene layout consistency.} The objects deviate from the arrangement of the ground truth, \eg, in row 1, SceneGen's chairs are vertically misaligned with the table, and those of MIDI and SAM~3D intersect the table and each other, respectively.
These results are also consistent with~\cref{tab:scene_generation_3dfront}, which shows that our method achieves superior geometry and comparable appearance performance.
The texture quality gap may stem from using TRELLIS.2's frozen material stage, which is not fine-tuned on scene data.

\begin{table}[t]
\centering
\caption{
\textbf{Scene generation comparison on real-world scenes.}
}
\label{tab:in_the_wild}
\small
\setlength{\tabcolsep}{3pt}
\renewcommand{\arraystretch}{0.95}
\resizebox{0.98\linewidth}{!}{%
\begin{tabular}{@{}lccccc@{}}
\toprule
Method & CD-S$\downarrow$ & F-Score-S$\uparrow$ & CD-O$\downarrow$ & F-Score-O$\uparrow$ & IoU-B$\uparrow$ \\
\midrule
MIDI     & 0.0513 & 15.62 & 0.4114 & 12.26 & 0.2683 \\
SceneGen & 0.0468 & 16.22 & 0.6209 & 9.12 & 0.2178 \\
3D-Fixer & \underline{0.0349} & \underline{26.81} & \underline{0.1455} & \underline{24.87} & \underline{0.4348} \\
I-Scene  & 0.0378 & 22.97 & 0.2806 & 19.36 & 0.3879 \\
\textbf{Ours} & \textbf{0.0338} & \textbf{27.12} & \textbf{0.1133} & \textbf{24.93} & \textbf{0.4493} \\
\bottomrule
\end{tabular}%
}
\end{table}
\noindent{\textbf{Generalization to real-world scenarios.}} To test our generalization on real-world scenarios, we evaluate on 50 randomly selected real-world scenes, 25 each from ScanNet++ and MetaScenes.
All baselines are trained on synthetic data for fair comparison; SAM~3D is excluded as it uses large-scale real-world data. \label{sec:in_the_wild}
In \cref{tab:in_the_wild}, our method achieves the best results on all five geometry metrics, confirming its generalization ability. Results on real-world outdoor inputs are also shown at the bottom of \cref{fig:qual_res}.

\begin{figure}[t]
    \centering
    \includegraphics[width=0.98\linewidth]{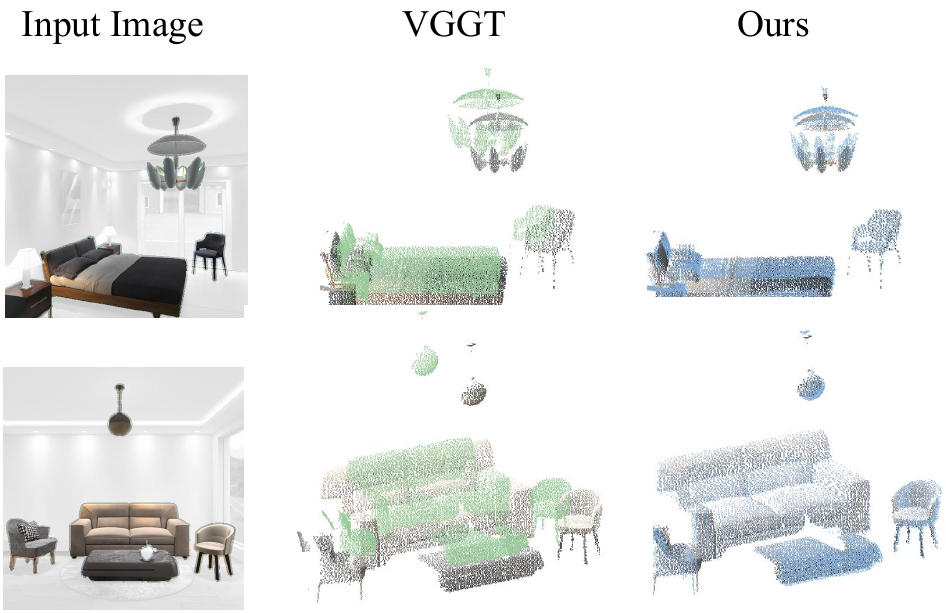}
    \caption{\textbf{Point map comparison} between the original VGGT (green) and ours (blue) on 3D-FRONT, with the ground truth in gray.}
    \label{fig:lora-vggt-results}
\end{figure}

\subsection{Ablation Studies}
\label{sec:ablation}
\cref{tab:ablation_stages} ablates the components of our method.
Row 1 corresponds to our base generator (\cref{sec:prelim}) without anchor guidance.
Adding Patch Anchoring and Anchor-Field Cross-Attention to the geometry stage (row 2) or the structure stage (row 3) improves all metrics, with a larger gain in the structure stage, which determines the scene layout.
Using them in both stages (row 4) yields the best results among these variants, reducing CD-S and CD-O of row 1 by 9\% and 10\%.
Training the reconstruction backbone jointly (row 5) further reduces CD-S and CD-O by 7\% and 24\% and raises the PCK of the anchors in both stages, indicating that jointly training generation and reconstruction provides more accurate correspondences between image patches and voxel tokens.

\begin{table}[t]
    \centering
    \small
    \setlength{\tabcolsep}{2.5pt}
    \caption{
    \textbf{Ablation study of components on  3D-FRONT.}
    Struct./Geom.: Patch Anchoring and Anchor-Field Cross-Attention in the structure/geometry stage;
    Joint.: jointly trained reconstruction backbone;
    PCK$_{\mathrm{S}}$/PCK$_{\mathrm{G}}$: anchor PCK@0.05 (\%) by stage.
}
    \label{tab:ablation_stages}
    \resizebox{\linewidth}{!}{%
    \begin{tabular}{@{}cccccccccc@{}}
        \toprule
        Struct. & Geom. & Joint. & CD-S$\downarrow$ & F-Score-S$\uparrow$ & CD-O$\downarrow$ & F-Score-O$\uparrow$ & IoU-B$\uparrow$ & PCK$_{\mathrm{S}}\uparrow$ & PCK$_{\mathrm{G}}\uparrow$ \\
        \midrule
        $\times$     & $\times$     & $\times$     & 0.01359 &   58.93 & 0.1098 & 41.44 & 0.5904 & -- & --\\
        $\times$     & $\checkmark$ & $\times$     & 0.01344 & 59.67 & 0.1083 & 42.08 & 0.6169 & -- & 44.2 \\
        $\checkmark$ & $\times$     & $\times$     & 0.01234 & 61.36 & 0.0993 & 44.42 & 0.6190 & 36.2 & -- \\
        $\checkmark$ & $\checkmark$ & $\times$     & \underline{0.01232} & \underline{61.90} & \underline{0.0990} & \underline{44.82} & \underline{0.6198} & 36.2 & 44.2 \\
        $\checkmark$ & $\checkmark$ & $\checkmark$ & \textbf{0.01151} & \textbf{64.43} & \textbf{0.0757} & \textbf{44.99} & \textbf{0.6208}  & \textbf{38.6} & \textbf{46.7} \\
        \bottomrule
    \end{tabular}}
\end{table}

\subsection{Generation Improves Reconstruction}
\label{sec:collab}

\begin{table}[t]
    \centering
    \small
    \setlength{\tabcolsep}{3pt}
    \caption{
        \textbf{Quantitative comparison with VGGT on point map reconstruction.} 3D-FRONT distances are in normalized units ($\tau_1=0.02$, $\tau_2=0.05$), the others in cm ($\tau_1=2$, $\tau_2=5$);
        F-Scores and coverage (Cov.) are in \%.
    }
    \label{tab:foreground_reconstruction}
    \resizebox{\linewidth}{!}{%
    \begin{tabular}{@{}llccccc@{}}
        \toprule
        Dataset & Method & Point L2 $\downarrow$ & CD $\downarrow$ & $F_{\tau_1}$ $\uparrow$ & $F_{\tau_2}$ $\uparrow$ & Cov.$_{\tau_2}$ $\uparrow$ \\
        \midrule
        \multirow{2}{*}{3D-FRONT}    & VGGT & 0.1034 & 0.0698 & 24.60 & 56.07 & 54.32 \\
                                     & Ours & \textbf{0.0503} & \textbf{0.0337} & \textbf{56.93} & \textbf{81.80} & \textbf{81.67} \\
        \midrule
        \multirow{2}{*}{NYUv2}       & VGGT & 46.44 & 33.11 & 4.40 & 12.89 & 10.70 \\
                                     & Ours & \textbf{40.47} & \textbf{27.99} & \textbf{6.16} & \textbf{17.43} & \textbf{16.14} \\
        \midrule
        \multirow{2}{*}{Hypersim}    & VGGT & 92.62 & 73.33 & 3.25 & 9.49 & 9.02 \\
                                     & Ours & \textbf{81.67} & \textbf{63.17} & \textbf{3.69} & \textbf{11.01} & \textbf{11.43} \\
        \midrule
        \multirow{2}{*}{ARKitScenes} & VGGT & 22.84 & 15.68 & 11.42 & 29.72 & 26.64 \\
                                     & Ours & \textbf{20.33} & \textbf{13.70} & \textbf{13.12} & \textbf{32.87} & \textbf{31.50} \\
        \bottomrule
    \end{tabular}}
\end{table}

\begin{figure*}[!t]
    \centering
    \includegraphics[width=\textwidth]{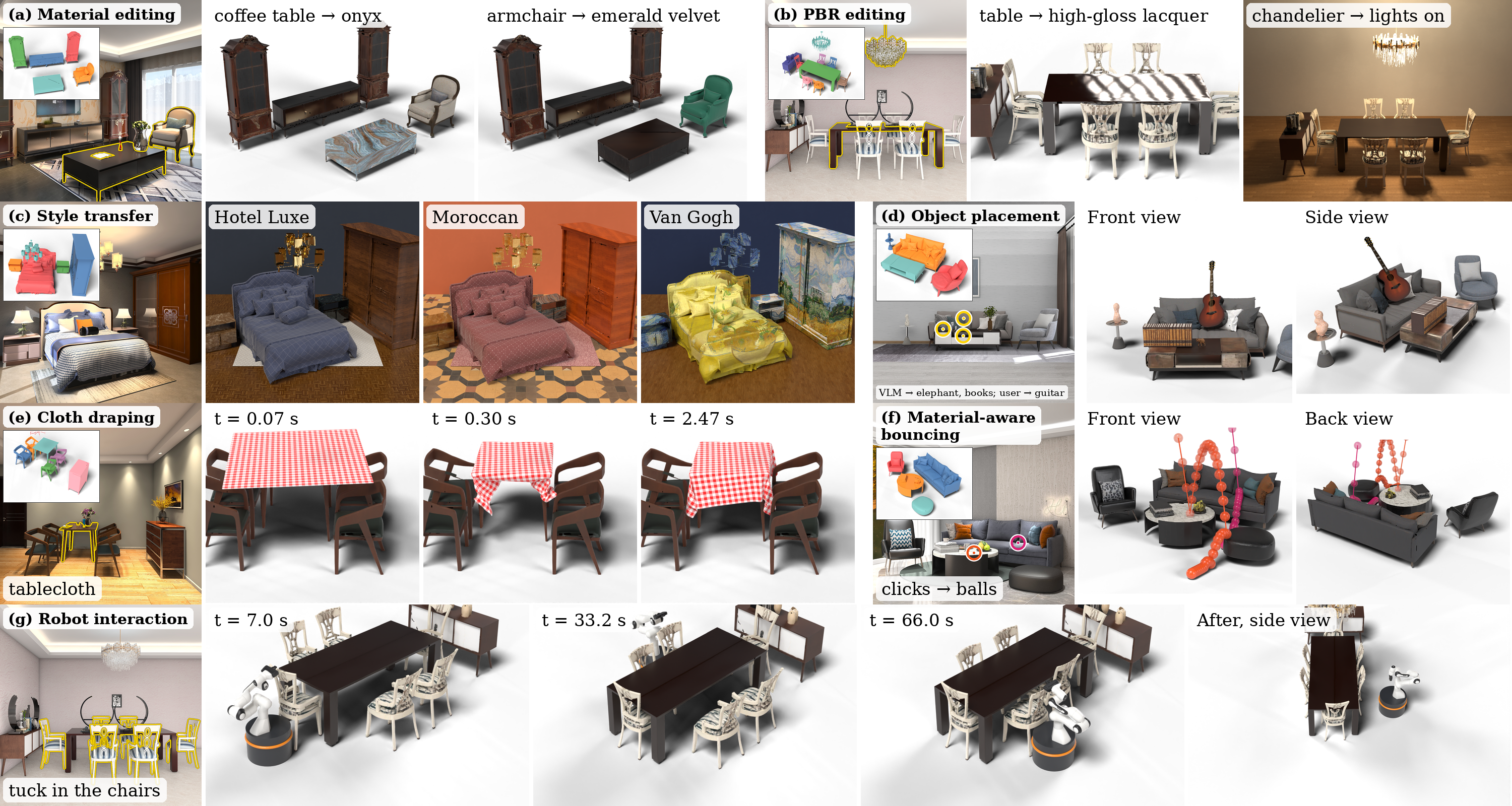}
    \caption{
        \textbf{Editing and physical simulation through the input image.}
        Each panel shows the 2D input and the generated scene.
    }
    \label{fig:apps_photo}
\end{figure*}

To further evaluate whether the generation branch also improves reconstruction, we compare point maps predicted by our adapted VGGT and the original frozen VGGT.
Evaluation uses 500 randomly selected images per dataset: one in-domain dataset (3D-FRONT) and three out-of-domain datasets (NYUv2, ARKitScenes, and Hypersim).
The input images are masked to preserve the object foreground, and the results are shown in \cref{tab:foreground_reconstruction} and \cref{fig:lora-vggt-results}. In \cref{tab:foreground_reconstruction}, our adapted VGGT achieves the best results on all geometry metrics across the four datasets, demonstrating accurate point map reconstruction. This is further confirmed in \cref{fig:lora-vggt-results}: the point maps predicted by our adapted VGGT align better with the ground truth, showing more consistent object positions and better-preserved relative positions between objects.

\subsection{Downstream Applications}
\label{sec:applications}
The anchor correspondences enable 3D instance segmentation, scene editing, and physical simulation; details and more results are given in the supplementary material.

\noindent{\textbf{3D Instance Segmentation.}}
\label{sec:lifting}
Via anchor attention, the input image's 2D instance masks are lifted to geometry-stage voxel instance probabilities and propagated into the generated geometry (\cref{sec:supp_lifting}).
We compare against mask projection with ground-truth or estimated cameras and Point-SAM~\cite{zhou2024pointsam}, prompted with points sampled from our labels.
In \cref{tab:lifting}, our method outperforms the baselines on both visible and hidden surfaces, and incorporating our anchor attention as a dense prompt for Point-SAM further improves segmentation.

\begin{table}[t]
    \centering
    \small
    \setlength{\tabcolsep}{3.5pt}
    \caption{
        \textbf{Lifting 2D instance masks onto generated 3D scenes} on the 3D-FRONT test set.
        All methods label the same generated meshes and surface samples.
        Camera: uses the GT camera.
    }
    \label{tab:lifting}

    \resizebox{\linewidth}{!}{%
    \begin{tabular}{@{}lccccc@{}}
        \toprule
        \multirow{2}{*}{Method} & \multirow{2}{*}{Camera} & \multicolumn{3}{c}{Instance mIoU $\uparrow$} & Sem. mIoU $\uparrow$ \\
        \cmidrule(lr){3-5} \cmidrule(l){6-6}
        & & All & Visible & Hidden & All \\
        \midrule
        Projection (GT camera) & $\checkmark$ & 24.38 & 50.75 & 10.31 & 24.73 \\
        Projection (est. camera) & $\times$ & 25.17 & 51.74 & 10.59 & 25.63 \\
        Point-SAM & $\times$ & 72.88 & 74.12 & 72.54 & 75.90 \\
        \midrule
       Ours & $\times$ & \underline{76.34} & \underline{76.93} & \underline{75.82} & \underline{79.01} \\
        Ours + Point-SAM & $\times$ & \textbf{78.23} & \textbf{78.78} & \textbf{77.81} & \textbf{81.31} \\
        \bottomrule
    \end{tabular}}
\end{table}

\noindent{\textbf{Scene Editing.}}
\label{sec:apps_photo}
Since the correspondence maps image regions to voxels, edits specified on the input image, by a user or a vision--language model (VLM), are propagated to the corresponding objects.
\cref{fig:apps_photo}a--d shows edits of object materials, physically based rendering (PBR) parameters, and scene style, and the insertion of an object at a location.

\noindent{\textbf{Physical Simulation.}}
With the 3D instance labels, the generated scene is separated into individual objects, and the VLM infers the physical parameters of each object from the input image.
With a physical agent, the scene thus serves as a simulation environment, as shown in \cref{fig:apps_photo}e--g.

\section{Conclusion}
We present PAGE, which bridges feed-forward reconstruction and holistic scene generation through 3D anchors.
Patch Anchoring and Anchor-Field Cross-Attention enable joint learning through differentiable correspondences: reconstruction guides generation, whose objectives supervise the reconstruction backbone.
PAGE excels on 3D-FRONT, generalizes to real-world scenes, improves point-map reconstruction, and supports diverse downstream applications.

\noindent\textbf{Limitations \& future work.}
PAGE still simplifies fine structures, reflecting limitations of the training data and base generator.
We plan to extend PAGE to multi-view inputs.

{
    \small
    \bibliographystyle{ieeenat_fullname}
    \bibliography{main}
}

\clearpage
\setcounter{section}{0}
\setcounter{figure}{0}
\setcounter{table}{0}
\setcounter{equation}{0}
\renewcommand{\thesection}{\Alph{section}}
\renewcommand{\thefigure}{S\arabic{figure}}
\renewcommand{\thetable}{S\arabic{table}}
\renewcommand{\theequation}{S\arabic{equation}}
\def\theHsection{S.\Alph{section}}
\def\theHfigure{S.\arabic{figure}}
\def\theHtable{S.\arabic{table}}
\def\theHequation{S.\arabic{equation}}
\twocolumn[\centering\Large Supplementary Material\\\vspace{1.0em}]
\makeatletter
\setlength{\@dblfptop}{0pt}
\makeatother

This supplementary material provides implementation details (\cref{sec:supp_impl}), the dataset construction (\cref{sec:supp_dataset}), the evaluation protocols (\cref{sec:supp_metrics}), additional results (\cref{sec:supp_ablation}), and details and further results for the applications (\cref{sec:supp_applications}).
Sections, figures, tables, and equations of this supplement are labeled with letters or the prefix S; references without them, \eg, \cref{sec:prelim}, \cref{tab:ablation_stages}, or \cref{eq:anchor}, are to the main paper.

\section{Implementation Details}
\label{sec:supp_impl}

We build on TRELLIS.2-4B~\cite{xiang2026trellis2}, whose decoders and material stage are frozen and used as released.

\paragraph{Features, fusion, and anchor heads.}
DINOv3~\cite{simeoni2025dinov3} and VGGT~\cite{wang2025vggt} both receive the masked input image, in which pixels outside the foreground masks are set to black.
The visual features are extracted with DINOv3 on a $32\times32$ patch grid; its five global tokens are not used, so each of the $1024$ tokens corresponds to one patch.
The reconstruction features are taken from the VGGT aggregator layers $\{4,11,17,23\}$ and bilinearly resampled from its $37\times37$ grid to the same $32\times32$ grid.
Each generator stage has its own fusion network and anchor head.
The fusion network projects every input feature to $1024$ channels and outputs $W\bar{\mathbf{F}}_d+\gamma\,\mathrm{MLP}(\bar{\mathbf{F}})$, where $\bar{\mathbf{F}}_d$ is the projected visual feature, $\bar{\mathbf{F}}$ the concatenation of all projected features, $W$ a linear map, and $\gamma$ a learned scale; the MLP consists of layer normalization, a linear layer, SiLU, and a zero-initialized linear layer.
The anchor head takes the layer-normalized fused feature concatenated with the normalized patch coordinate and consists of a linear layer with $256$ channels, a GELU activation, and a zero-initialized output layer with three channels.

\paragraph{Anchor fields and losses.}
Anchor-Field Cross-Attention is used in blocks 9, 19, and 29 of the 30 cross-attention blocks of each stage, with $\sigma=1/16$, the size of one structure voxel.
The field strength $\beta$ is warmed up linearly from $0$ to $0.25$ during reconstruction-to-generation training and is kept fixed afterwards.
The loss weights are $\lambda_a=1$, $\lambda_f=0.01$, and $\lambda_r=0.88$.

\paragraph{Training.}
All models are trained on 8 NVIDIA RTX 4090 GPUs using AdamW without weight decay, with a learning rate of $10^{-5}$, or $10^{-4}$ for the anchor heads, and gradients clipped at a norm of $0.5$.
Training proceeds in three steps:
(i)~the base generator (\cref{sec:prelim}) is initialized from the released TRELLIS.2 weights, and the fusion network and rank-16 LoRA~\cite{hu2021lora} adapters of the cross-attention of each stage are trained with the flow-matching objective;
(ii)~in reconstruction-to-generation training (\cref{sec:adaptation}), the anchor heads and Anchor-Field Cross-Attention are added, and the fusion networks, LoRA adapters, and anchor heads are trained;
(iii)~in generation-to-reconstruction training, the generator is frozen, and rank-8 LoRA adapters in the attention projections of all 48 VGGT blocks are trained.
In steps (i) and (ii), the two generator stages are trained independently with the reconstruction backbone frozen; in all steps, the geometry stage is conditioned on the ground-truth structure.

\paragraph{Sampling.}
Both stages are sampled with 12 Euler steps and a classifier-free guidance scale of $7.5$, applied in the time interval $[0.6,1]$; the geometry latent is decoded at resolution $512$.

\section{Dataset Construction}
\label{sec:supp_dataset}

We use the rendered scene images and annotations released with
3D-FUTURE~\cite{fu20213dfuture}, the furniture collection of
3D-FRONT~\cite{fu20213dfront}.
\Cref{tab:supp_dataset_cleaning} lists the number of scenes after each
cleaning step, and \cref{tab:supp_dataset_stats} summarizes the result.

\paragraph{Source data.}
We start from the official 3D-FUTURE split of 14,761 training and 5,479
test images, which contain 73,513 and 28,484 annotated furniture
instances.
The annotation of an instance gives its category (one of 34),
its visible instance mask at the full image resolution,
the ID of its CAD model, and its pose, \ie, a $3\times3$ matrix and a
translation in the camera frame.
Each CAD model consists of a triangle mesh, a material file, and a texture
image.
We keep the official split and treat each image as one scene.

\paragraph{Rule 1: complete annotations.}
Some instances have no CAD model ID.
We treat such furniture as background:
it has no instance mask and is not part of the ground truth.
Every remaining instance must have a pose, an existing mesh and material
file, and a texture that can be decoded.
If any remaining instance fails one of these checks, the whole scene is
discarded.
A scene must also have its image and a valid field of view.
Every retained instance has a non-empty instance mask; the smallest covers 800 pixels.

\paragraph{Rule 2: number of objects.}
We keep scenes with 2 to 7 remaining instances,
counting repeated CAD models separately.
The upper bound equals the maximum number of assets per scene
used by SceneGen~\cite{meng2026scenegen}.
SceneGen randomly selects 7 assets from larger scenes;
we discard these scenes instead, so that every retained instance has a
3D target.

\paragraph{Rule 3: no interpenetration.}
We place the triangle mesh of each instance with its pose and test every
pair of instances in a scene on the meshes themselves;
bounding boxes are used only to cull pairs.
A scene is discarded if any pair shows one of the following:
(i) the two surfaces cross, \ie, they intersect along a segment of
positive length;
(ii) one object lies inside a closed component of the other;
(iii) the two objects have identical non-planar geometry at the same
pose, \ie, a duplicated placement.
Contacts along faces, edges, or points are retained.
Distances below
$\epsilon=10^{-6}\cdot\max(1,d)$, where $d$ is the diagonal of the
scene bounding box in the original units, are treated as contact.

\paragraph{Ground truth.}
The ground-truth scene is the union of the posed CAD meshes of all
retained instances, together with their textures.

\paragraph{Relation to prior data splits.}
Like SceneGen~\cite{meng2026scenegen}, which uses 3D-FUTURE with 12K training and 4.8K test scenes, we use the original 3D-FUTURE images and annotations;
like MIDI~\cite{huang2025midi}, we discard scenes with interpenetrating furniture.

\begin{table}[t]
    \centering
    \small
    \caption{\textbf{Dataset cleaning.} Number of 3D-FUTURE scenes remaining after each cleaning
    step.}
    \label{tab:supp_dataset_cleaning}
    \begin{tabular}{@{}lrr@{}}
        \toprule
        Step & Train & Test \\
        \midrule
        Official split & 14,761 & 5,479 \\
        Rule 1: complete annotations & 11,282 & 4,000 \\
        Rule 2: 2--7 objects & 10,383 & 3,793 \\
        Rule 3: no interpenetration & \textbf{9,390} & \textbf{3,345} \\
        \bottomrule
    \end{tabular}
\end{table}

\begin{table}[t]
    \centering
    \small
    \setlength{\tabcolsep}{4pt}
    \caption{\textbf{Statistics of the cleaned dataset.}
    Objects are counted as instances; unseen CAD models appear in no training scene.}
    \label{tab:supp_dataset_stats}
    \begin{tabular}{@{}lrr@{}}
        \toprule
        & Train & Test \\
        \midrule
        Scenes & 9,390 & 3,345 \\
        Objects & 34,496 & 14,549 \\
        Objects per scene (mean) & 3.67 & 4.35 \\
        Distinct CAD models & 6,178 & 6,084 \\
        \quad unseen in training & -- & 2,506 \\
        \midrule
        \multicolumn{3}{@{}l}{\emph{Scenes by number of objects}} \\
        \quad 2 & 1,744 & 114 \\
        \quad 3 & 2,964 & 767 \\
        \quad 4 & 2,513 & 1,114 \\
        \quad 5 & 1,261 & 769 \\
        \quad 6 & 597 & 348 \\
        \quad 7 & 311 & 233 \\
        \midrule
        \multicolumn{3}{@{}l}{\emph{Objects by super-category}} \\
        \quad Cabinet/Shelf/Desk & 13,960 & 5,572 \\
        \quad Sofa & 6,625 & 2,705 \\
        \quad Lighting & 4,930 & 2,308 \\
        \quad Chair & 4,199 & 1,912 \\
        \quad Bed & 2,044 & 924 \\
        \quad Table & 1,722 & 716 \\
        \quad Pier/Stool & 1,016 & 412 \\
        \bottomrule
    \end{tabular}
\end{table}

\section{Evaluation Protocols}
\label{sec:supp_metrics}

Following MIDI~\cite{huang2025midi} and SceneGen~\cite{meng2026scenegen}, we evaluate the geometry of generated scenes with the Chamfer Distance (CD) and F-Score at the scene and object levels, and the layout with the volumetric IoU of object bounding boxes (IoU-B).
All methods are evaluated with the same pipeline.
The appearance, point map, and anchor metrics and the real-world evaluation are described in \cref{sec:supp_metrics_appearance,sec:supp_metrics_pointmap,sec:supp_metrics_anchor,sec:supp_realworld}.

\subsection{Geometry Metrics}
\label{sec:supp_metrics_geometry}

\paragraph{Coordinate frame.}
The ground truth (GT) of a test scene (\cref{sec:supp_dataset}) is expressed in a canonical frame whose $y$-axis points up, scaled so that the longest side of the scene bounding box equals $0.9$.
Each prediction is expressed in the same frame according to the output convention of its method.
Unless stated otherwise, distances and thresholds are given in these canonical units.

\paragraph{Instance correspondence.}
The $k$-th GT instance corresponds to the $k$-th input instance,
\ie, the $k$-th given 2D instance mask.
For a method that outputs one mesh per instance, the predicted object
$\hat{\mathcal{O}}_k$ is the mesh of instance $k$.
For a method that outputs a single scene mesh with a per-face instance
assignment, $\hat{\mathcal{O}}_k$ is the set of faces assigned to
instance $k$.
An instance is \emph{missing} if the method produces no surface for it.

\paragraph{Surface sampling.}
All point sets are sampled uniformly by area with fixed random seeds, so the evaluation is deterministic:
$N_s=30{,}000$ points from the entire predicted and GT scene surfaces ($\mathcal{P}$ and $\mathcal{G}$),
and $N_o=10{,}240$ points from each predicted object $\hat{\mathcal{O}}_k$ and each GT instance ($\hat{\mathcal{P}}_k$ and $\mathcal{G}_k$).

\paragraph{Chamfer Distance and F-Score.}
For a prediction $\mathcal{X}=\{\mathbf{x}_i\}_{i=1}^{N}$ and the GT $\mathcal{Y}=\{\mathbf{y}_j\}_{j=1}^{M}$, let $d(\mathbf{x},\mathcal{Y})=\min_{\mathbf{y}\in\mathcal{Y}}\lVert\mathbf{x}-\mathbf{y}\rVert_2$.
The Chamfer Distance is
\begin{equation}
    \mathrm{CD}(\mathcal{X},\mathcal{Y}) = \frac{1}{2}\Big(
        \frac{1}{N}\sum_{i=1}^{N} d(\mathbf{x}_i,\mathcal{Y})
      + \frac{1}{M}\sum_{j=1}^{M} d(\mathbf{y}_j,\mathcal{X})\Big).
    \label{eq:supp_cd}
\end{equation}
For a threshold $\tau$, the precision $\mathrm{P}_{\tau}$ and the recall $\mathrm{R}_{\tau}$ are the fractions of $\mathcal{X}$ and of $\mathcal{Y}$, respectively, whose distance to the other set is below $\tau$,
and the F-Score is $\mathrm{F}_{\tau}=2\,\mathrm{P}_{\tau}\mathrm{R}_{\tau}/(\mathrm{P}_{\tau}+\mathrm{R}_{\tau})$, or $0$ if $\mathrm{P}_{\tau}+\mathrm{R}_{\tau}=0$.

\paragraph{Scene alignment.}
A generated scene may differ from the GT by a rotation about the vertical axis, an isotropic scale, and a translation.
Similar to I-Scene~\cite{ling2026i_scene}, we estimate one rigid-plus-scale transformation $T^{*}$ per scene and use it for the scene-level metrics, IoU-B, and the object-level metrics of that scene.
It is computed in four steps.
\begin{enumerate}
    \item \emph{Initialization.}
    For each yaw angle $\theta\in\{0^{\circ},5^{\circ},\dots,355^{\circ}\}$, the prediction is rotated by $R_y(\theta)$ about the $y$-axis,
    and the axis-aligned bounding box (AABB) of its vertices is matched to the GT AABB:
    the scale $s_{\theta}$ equalizes their longest sides, and the translation $\mathbf{t}_{\theta}$ aligns their centers,
    giving $T_{\theta}(\mathbf{x})=s_{\theta}R_y(\theta)\mathbf{x}+\mathbf{t}_{\theta}$.
    \item \emph{Ranking.}
    The $72$ initial poses are ranked by the CD (\cref{eq:supp_cd}) between random subsets of $4{,}096$ scene samples per side, and the best $5$ are kept.
    \item \emph{Refinement.}
    Each kept pose is refined by symmetric point-to-point rigid ICP with nearest-neighbor correspondences in both directions and closed-form Kabsch updates of the rotation and translation without reflections, keeping $s_{\theta}$ fixed,
    for at most $50$ iterations or until the symmetric squared-distance objective no longer decreases.
    \item \emph{Selection.}
    $T^{*}$ is the pose with the lowest CD on the full scene samples among all visited poses, including the $5$ kept initial poses.
\end{enumerate}

\paragraph{Scene-level metrics.}
The scene-level metrics are
$\text{CD-S}=\mathrm{CD}(T^{*}(\mathcal{P}),\mathcal{G})$ and
$\text{F-Score-S}=\mathrm{F}_{\tau}(T^{*}(\mathcal{P}),\mathcal{G})$
with $\tau=0.01$, about $1.1\%$ of the longest side of the scene.
They use samples of the whole surface and therefore do not depend on how the predicted geometry is divided into objects.

\paragraph{IoU-B.}
IoU-B measures whether each object occupies the correct region of the scene.
With $B(\cdot)$ the AABB of a point set in the canonical frame, the IoU-B of instance $k$ is
\begin{equation}
    \text{IoU-B}_k = \frac{\mathrm{vol}\big(B(T^{*}(\hat{\mathcal{P}}_k))
        \cap B(\mathcal{G}_k)\big)}
    {\mathrm{vol}\big(B(T^{*}(\hat{\mathcal{P}}_k))
        \cup B(\mathcal{G}_k)\big)}.
    \label{eq:supp_ioub}
\end{equation}
It penalizes errors in the position, the extent, and, through the axis-aligned boxes, the orientation of each object.

\paragraph{Object-level metrics.}
The predicted object samples are transformed only by $T^{*}$, without per-object registration,
so object-level metrics reflect both the shape of an object and its placement in the scene:
an object with an accurate shape but a wrong position, scale, or orientation is penalized.
To make thresholds comparable across objects of different sizes, both point sets are expressed relative to the AABB of the GT object:
with $\mathbf{c}_k$ and $\ell_k$ the center and the longest side of $B(\mathcal{G}_k)$, a point $\mathbf{x}$ is mapped to $\tilde{\mathbf{x}}=(\mathbf{x}-\mathbf{c}_k)/\ell_k$,
an isotropic normalization that preserves aspect ratios.
For the normalized sets $\tilde{\mathcal{P}}_k$ (from $T^{*}(\hat{\mathcal{P}}_k)$) and $\tilde{\mathcal{G}}_k$, the metrics are
$\text{CD-O}_k=\mathrm{CD}(\tilde{\mathcal{P}}_k,\tilde{\mathcal{G}}_k)$ and
$\text{F-Score-O}_k=\mathrm{F}_{\tau}(\tilde{\mathcal{P}}_k,\tilde{\mathcal{G}}_k)$
with $\tau=0.025$, \ie, $2.5\%$ of the longest side of the GT object.

\paragraph{Aggregation.}
Scene-level metrics are averaged over test scenes, and IoU-B and the object-level metrics over all GT instances of the test set, so that every object has equal weight.
A missing instance receives $\text{F-Score-O}=0$ and $\text{IoU-B}=0$ and is excluded from the CD-O average, as its CD-O is undefined.

\paragraph{Relation to prior protocols.}
MIDI~\cite{huang2025midi} and SceneGen~\cite{meng2026scenegen} report the same five quantities, and our definitions follow them with three differences.
(i)~Our CD averages the two directional terms (\cref{eq:supp_cd}); summing them gives twice our values.
(ii)~The public SceneGen evaluation samples a fixed number of points per object, so every object contributes equally regardless of its size, whereas we sample the scene surface uniformly by area.
(iii)~It normalizes each object per axis to $[-0.95,0.95]^{3}$ and registers it rigidly to its GT counterpart before computing object-level metrics with $\tau=0.1$, about $5\%$ of the normalized extent of $1.9$ and twice our threshold;
this removes placement errors and changes aspect ratios, so these metrics measure shape alone, whereas ours keep the scene-level pose and normalize isotropically.

\subsection{Appearance Metrics}
\label{sec:supp_metrics_appearance}

We follow the rendering protocol of SceneGen~\cite{meng2026scenegen} and use its metric implementation.
Each predicted scene is transformed by $T^{*}$ (\cref{sec:supp_metrics_geometry}) and rendered with Blender Cycles from the camera of the input image,
with the five point lights and the render settings (128 samples with denoising) of the SceneGen evaluation;
all renderings are composited on a white background.
Every method is rendered with the appearance it produces:
the baselines with their own textures, where the meshes of MIDI are textured with MV-Adapter~\cite{huang2025mvadpter} and the vertex colors of SAM~3D~\cite{chen2026sam3d} are rendered with the default material,
and ours with the textures of the frozen material stage of TRELLIS.2~\cite{xiang2026trellis2}.
PSNR, SSIM~\cite{wang2004ssim}, LPIPS~\cite{zhang2018pips} (AlexNet), and DINO-S, the cosine similarity of the image embeddings of DINOv2~\cite{oquab2023dinov2} ViT-L/14 with registers, are computed between the rendering of each prediction and the input image and averaged over scenes.

\subsection{Point Map Reconstruction}
\label{sec:supp_metrics_pointmap}

\paragraph{Inputs and ground truth.}
For each dataset, 500 images that contain annotated furniture are selected with a fixed random seed from the test split, or from the validation split for ARKitScenes~\cite{baruch2021arkitscenes}.
The original VGGT and our jointly trained backbone take the same input image, resized to $518\times518$ pixels, in which only the furniture regions are kept and the background is set to black.
For 3D-FRONT, pixel-aligned GT points are obtained by casting camera rays against the GT meshes and are normalized by their mean distance to the camera;
for NYUv2~\cite{silberman2012indoor} and ARKitScenes, the valid official depth maps are back-projected with the camera intrinsics;
for Hypersim~\cite{roberts2021hypersim}, the official per-pixel positions are transformed into metric camera coordinates.
On NYUv2, ARKitScenes, and Hypersim, points with a depth outside $(0.1, 20)$\,m are invalid.
The furniture regions, which select the predicted and GT points, are given by the official instance annotations,
except for ARKitScenes, where they are estimated with SAM~\cite{kirillov2023segment} (ViT-B) guided by the official 3D bounding boxes and the visible geometry.
The GT point maps and masks are resampled to the $518\times518$ input grid by nearest-neighbor interpolation, invalid GT points are excluded, and the masks are eroded by one pixel.

\paragraph{Alignment and metrics.}
For each prediction, a single scale factor is estimated on a fixed random 20\% of the valid furniture pixels,
and the metrics are computed on the remaining 80\%, without rotation, translation, or ICP alignment.
The point L2 error measures the distance between pixel-corresponding points;
the Chamfer Distance (\cref{eq:supp_cd}), the F-Score at two thresholds $\tau_1$ and $\tau_2$, and the coverage of the visible ground-truth surface at $\tau_2$ measure the reconstructed surface.
Distances on 3D-FRONT are in normalized units ($\tau_1=0.02$, $\tau_2=0.05$), and those on the other datasets are in centimeters ($\tau_1=2$, $\tau_2=5$).
Point-set metrics are computed after deduplication on a voxel grid of $1$\,cm ($0.01$ normalized units on 3D-FRONT),
and the results are averaged over the instances in each image and then over the images.

\subsection{Anchor Accuracy}
\label{sec:supp_metrics_anchor}

The anchors predicted by the anchor head of each stage (\cref{eq:anchor}) are compared with the ground-truth anchors $\mathbf{X}_p^{*}$ of \cref{sec:perception},
\ie, the mean of the visible GT surface points of each patch in the scene frame; patches without visible GT surface have no GT anchor and are excluded.
PCK@0.05 is the percentage of patches whose predicted anchor lies within a Euclidean distance of $0.05$ of its GT anchor, less than one structure voxel ($1/16$);
it is computed per scene with equal weight for every instance and averaged over the test scenes.
PCK$_{\mathrm{S}}$ and PCK$_{\mathrm{G}}$ in \cref{tab:ablation_stages} evaluate the anchors of the structure and geometry stages, respectively.

\subsection{Real-World Scenes}
\label{sec:supp_realworld}

For the real-world evaluation of \cref{sec:scene_recon}, we take, for each scene of ScanNet++~\cite{yeshwanth2023scannet++} and MetaScenes~\cite{yu2025metascenes},
one image that shows 2 to 7 furniture instances and resample it, by a rotation about the camera center, into a virtual pinhole view of $768\times768$ pixels with a level horizon.
The field of view is $60^\circ$ for ScanNet++ and $42^\circ$ for the ScanNet images of MetaScenes, the largest square view that the vertical field of view of the ScanNet color camera covers.
The instance masks are rendered from the annotated scan meshes in this view, with occlusion, and refined with SAM~2~\cite{ravi2025sam2}.
The GT consists of the annotated laser-scan meshes for ScanNet++ and of the object replica models for MetaScenes, expressed in the camera frame.
All methods are evaluated with the protocol of \cref{sec:supp_metrics_geometry}, and scene-level metrics are averaged over the 50 scenes.

\section{Additional Results}
\label{sec:supp_ablation}

\subsection{Generator Backbone Comparison: TRELLIS vs. TRELLIS.2}
\label{sec:supp_generator}

To examine whether the improvements depend on the generator, we repeat the ablation of the generator components (\cref{tab:ablation_stages}) with TRELLIS~\cite{xiang2024trellis} in place of TRELLIS.2.

\paragraph{Setup.}
TRELLIS generates a sparse structure and then a structured latent on it, both conditioned on image features through cross-attention; we refer to the two as its structure and geometry stages.
The base generator, Patch Anchoring, and Anchor-Field Cross-Attention are built and trained as for TRELLIS.2 (\cref{sec:supp_impl}) on the same training scenes,
and all variants are evaluated on the test set of \cref{tab:ablation_stages}.
The released rows apply the official weights of each generator to the masked scene image without scene training.

\paragraph{Results.}
As shown in \cref{tab:supp_generator}, the released generators fall far behind the corresponding base generators, and the components show the same trend with TRELLIS as with TRELLIS.2 (\cref{tab:ablation_stages}):
Patch Anchoring and Anchor-Field Cross-Attention improve the base generator when used in either stage or in both, with a larger gain in the structure stage.
Our method is therefore also effective with TRELLIS, and its improvements are not specific to TRELLIS.2.
Besides, our method based on TRELLIS also achieves leading performance compared with baseline methods (compare with main paper \Cref{tab:scene_generation_3dfront}).

\begin{table*}[t]
    \centering
    \small
    \setlength{\tabcolsep}{4pt}
    \caption{
        \textbf{Ablation with TRELLIS and TRELLIS.2 as the generator} on the 3D-FRONT test set.
    }
    \label{tab:supp_generator}
    \begin{tabular}{@{}lcccccccccc@{}}
        \toprule
        Method & Struct. & Geom. & Joint. & CD-S$\downarrow$ & F-Score-S$\uparrow$ & CD-O$\downarrow$ & F-Score-O$\uparrow$ & IoU-B$\uparrow$ & PCK$_{\mathrm{S}}\uparrow$ & PCK$_{\mathrm{G}}\uparrow$ \\
        \midrule
        \multicolumn{11}{@{}l}{\emph{Built on TRELLIS}} \\
        Released & $\times$ & $\times$ & $\times$ & 0.05846 & 17.46 & -- & -- & -- & -- & -- \\
        Base generator & $\times$ & $\times$ & $\times$ & 0.01563 & 51.99 & 0.1031 & 38.15 & 0.5103 & -- & -- \\
        Ours & $\times$ & $\checkmark$ & $\times$ & 0.01547 & 52.59 & 0.0993 & 40.74 & 0.5215 & -- & 37.2 \\
        Ours & $\checkmark$ & $\times$ & $\times$ & 0.01426 & 56.02 & 0.0923 & 41.07 & 0.5607 & 35.3 & -- \\
        Ours & $\checkmark$ & $\checkmark$ & $\times$ & 0.01415 & 56.42 & 0.0914 & 41.15 & 0.5645 & 35.3 & 37.2 \\
        \midrule
        \multicolumn{11}{@{}l}{\emph{Built on TRELLIS.2}} \\
        Released & $\times$ & $\times$ & $\times$ & 0.02856 & 35.54 & -- & -- & -- & -- & -- \\
        Base generator & $\times$ & $\times$ & $\times$ & 0.01359 & 58.93 & 0.1098 & 41.44 & 0.5904 & -- & -- \\
        Ours & $\checkmark$ & $\checkmark$ & $\times$ & 0.01232 & 61.90 & 0.0990 & 44.82 & 0.6198 & 36.2 & 44.2 \\
        Ours & $\checkmark$ & $\checkmark$ & $\checkmark$ & 0.01151 & 64.43 & 0.0757 & 44.99 & 0.6208 & 38.6 & 46.7 \\
        \bottomrule
    \end{tabular}
\end{table*}

\subsection{Patch--Voxel Correspondence}
\label{sec:supp_correspondence}

To examine whether Anchor-Field Cross-Attention relates each voxel token to the image patches that depict it, we measure where the geometry-stage cross-attention of each voxel is directed in the input image.

\paragraph{Setup.}
We compare the base generator (\cref{sec:prelim}) with our geometry stage in the setting of \cref{tab:lifting}:
both attend from the same generated structures, and the attention is averaged over heads and over blocks 9, 19, and 29 at the final denoising step.
For an occupied voxel $q$, the target patches are the patches whose ground-truth anchor $\mathbf{X}_p^{*}$ lies within the trilinear support of $q$,
\ie, the patches that depict the surface at $q$ and receive a nonzero target weight $T_{qp}$ in \cref{eq:field_loss}.
Voxels without target patches are not visible in the input image and are excluded.
We report the attention mass on the target patches (Patch), on the target patches and their neighbors on the patch grid (${\pm}1$ patch),
and on all patches of the instance whose ground-truth surface is nearest to the voxel (Object),
together with the percentage of voxels whose highest attention falls into the latter two sets.
We further report the attention-weighted distance between the voxel center and the ground-truth anchors in geometry voxels ($1/32$), computed over the patches with a ground-truth anchor.
All values are averaged over the visible voxels of each scene and then over the scenes.

\begin{figure*}[t]
    \centering
    \includegraphics[width=\textwidth]{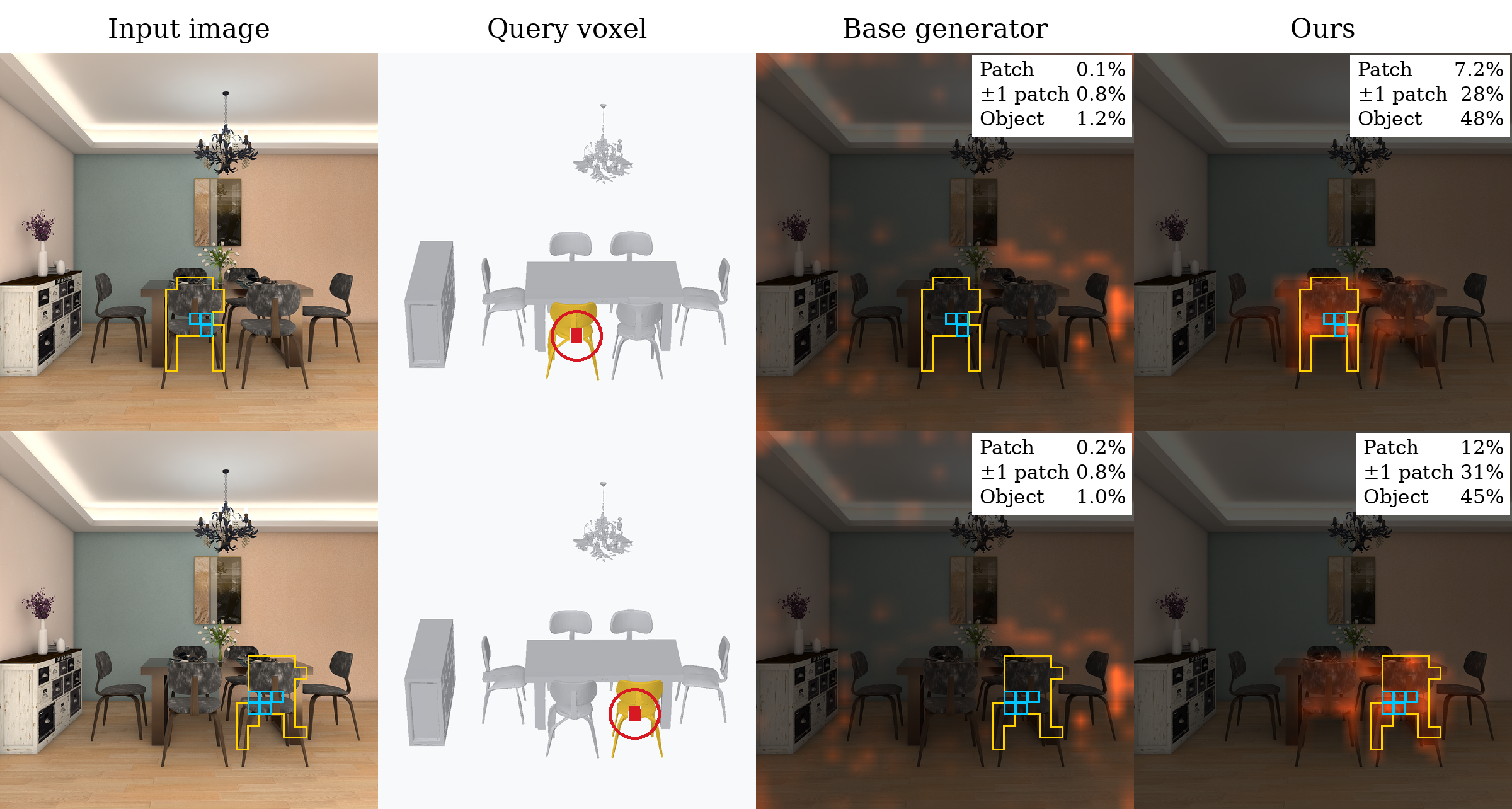}
    \caption{
        \textbf{Attention of voxels on identical chairs.}
        Each row queries one voxel (red, second column) of one of six identical chairs (highlighted), both selected with the ground truth,
        and shows its geometry-stage cross-attention over the input image (last two columns).
        Cyan squares mark the target patches of the voxel, the yellow outline marks the chair, and the numbers give its attention mass on the patch sets of \cref{tab:supp_correspondence}.
    }
    \label{fig:supp_correspondence}
\end{figure*}

\paragraph{Results.}
As shown in \cref{tab:supp_correspondence}, the attention of the base generator is unrelated to the location of the voxel:
it places less attention on the correct object than a uniform distribution would.
With Anchor-Field Cross-Attention, each voxel attends to the patches that depict it:
over $80\%$ of its attention falls on the correct object, and nearly $30\%$ within one patch of its target patches.
\Cref{fig:supp_correspondence} illustrates this for two of six identical chairs:
the attention of the base generator spreads over the image, whereas ours concentrates on the queried chair and separates it from its identical neighbors.
The anchors thus establish patch-level correspondences between the image and the generated scene,
which also underlie the instance labels of \cref{sec:lifting}.

\begin{table}[t]
    \centering
    \small
    \setlength{\tabcolsep}{3pt}
    \caption{
        \textbf{Patch--voxel correspondence} of the geometry-stage cross-attention on the 3D-FRONT test set, with the measures of \cref{sec:supp_correspondence}:
        attention mass and top-1 rate (\%), and attention-weighted anchor distance (voxels).
        Uniform: attention spread equally over all patches.
        All differences between ours and the base generator are significant (paired bootstrap over scenes).
    }
    \label{tab:supp_correspondence}
    \resizebox{\linewidth}{!}{%
    \begin{tabular}{@{}lcccccc@{}}
        \toprule
        \multirow{2}{*}{Method} & \multicolumn{3}{c}{Mass $\uparrow$} & \multicolumn{2}{c}{Top-1 $\uparrow$} & \multirow{2}{*}{Dist. $\downarrow$} \\
        \cmidrule(lr){2-4} \cmidrule(lr){5-6}
        & Patch & ${\pm}1$ & Obj. & ${\pm}1$ & Obj. & \\
        \midrule
        Uniform & 0.23 & 1.22 & 8.01 & -- & -- & 12.48 \\
        Base generator & 0.08 & 0.78 & 2.76 & 0.84 & 0.01 & 12.55 \\
        Ours & \textbf{8.40} & \textbf{29.66} & \textbf{82.54} & \textbf{61.76} & \textbf{93.74} & \textbf{4.23} \\
        \bottomrule
    \end{tabular}}
\end{table}

\subsection{Generation for Stylized and Outdoor Images}
\label{sec:supp_generated}

\begin{figure*}[t]
    \centering
    \includegraphics[width=\textwidth]{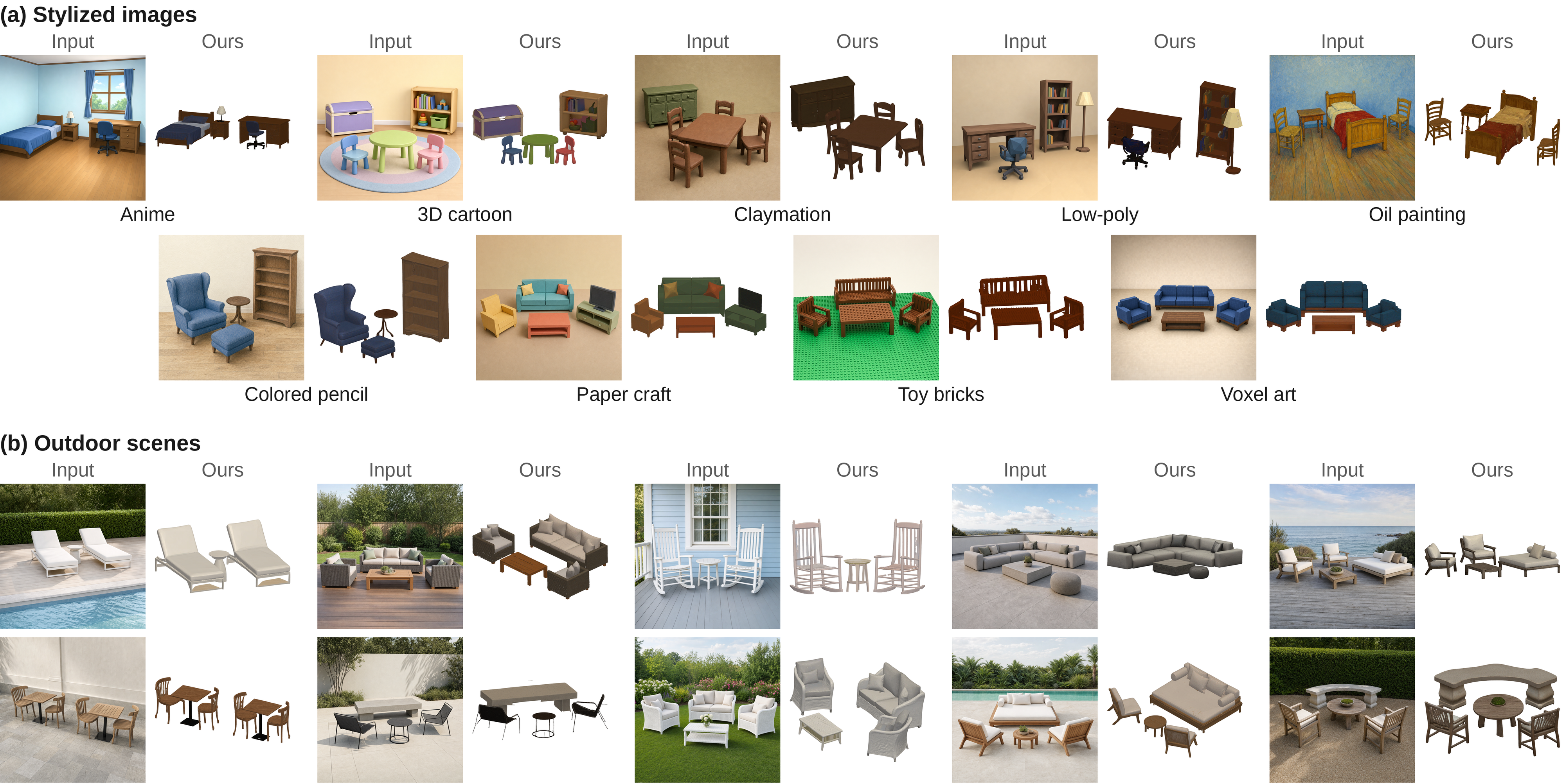}
    \caption{
        \textbf{Results on stylized and outdoor images.}
        The model is trained on 3D-FRONT scenes only and applied without fine-tuning.
    }
    \label{fig:supp_generated}
\end{figure*}

\Cref{fig:supp_generated} shows selected results on images outside the training domain:
furniture scenes in nine styles, \eg, anime, claymation, oil painting, and voxel art, and outdoor furniture scenes.
Instance masks are obtained with SAM~3~\cite{carion2026sam} from text prompts of furniture categories.
Small holes of the generated meshes are filled with the hole filling of TRELLIS.2~\cite{xiang2026trellis2}, and the appearance is produced by its frozen material stage.
The layout and the shapes of the furniture are recovered in styles that differ strongly from the renderings of 3D-FRONT, as well as for outdoor furniture such as sun loungers, rocking chairs, and wicker sofas.

\section{Applications}
\label{sec:supp_applications}

\subsection{3D Instance Segmentation}
\label{sec:supp_lifting}

\begin{figure*}[t]
    \centering
    \includegraphics[width=\textwidth]{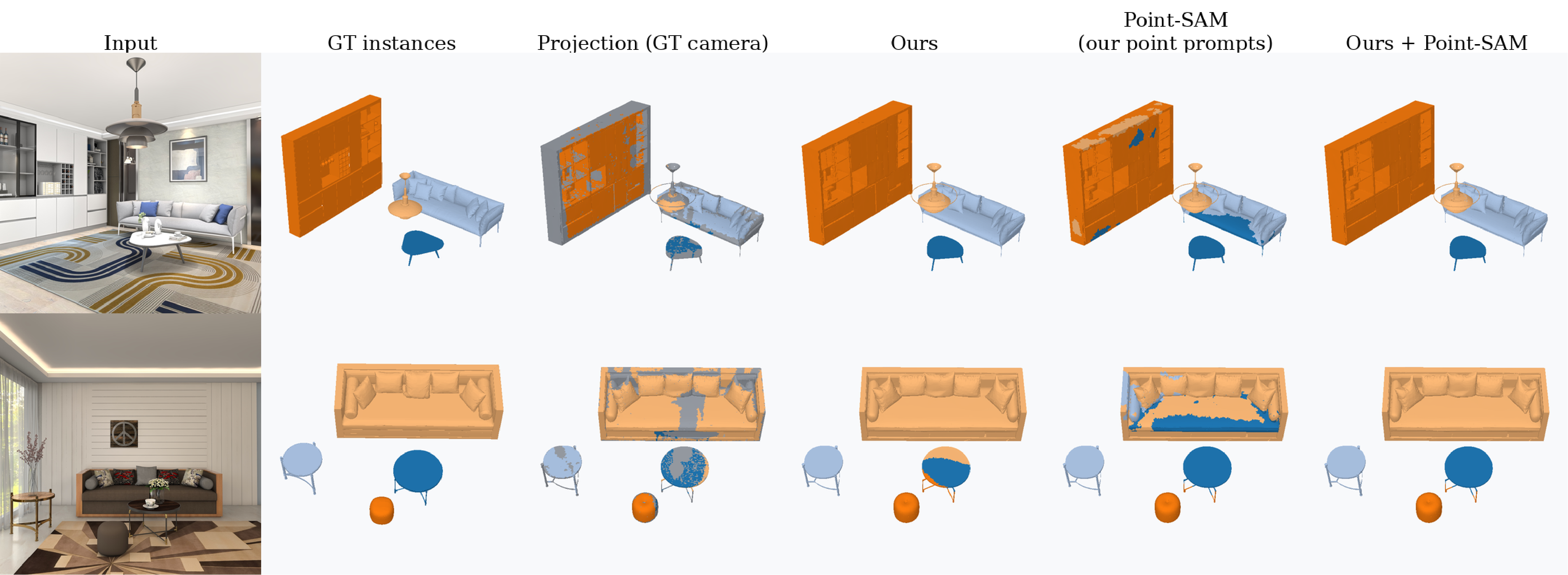}
    \caption{
        \textbf{Lifting 2D instance masks onto generated scenes} (\cref{sec:lifting}); unlabeled surfaces are gray.
    }
    \label{fig:lifting_examples}
\end{figure*}

We detail how the instance labels of \cref{sec:lifting} are computed and evaluated, describe the compared methods, and compare our labels with labels read from the structure stage;
\cref{fig:lifting_examples} shows examples.

\paragraph{Instance patch masks.}
The image condition consists of $32\times32$ patches of $16\times16$ pixels on a $512\times512$ canvas.
We resize each 2D instance mask to this canvas and assign a patch to an instance if the mask covers at least $30\%$ of its pixels.
A patch on an instance boundary may thus belong to several instances; we keep only patches with a single owner and denote the patches of instance $k$ by $\mathcal{P}_k$, $k=1,\dots,K$.

\paragraph{Attention readout.}
Let $A\in\mathbb{R}^{N\times1024}$ be the cross-attention from the $N$ occupied voxels of the $32^3$ geometry stage to the image patches, averaged over heads and over blocks 9, 19, and 29 at the final denoising step.
The probability that voxel $v$ belongs to instance $k$ is its attention mass on the patches of $k$, renormalized over all instance patches:
\begin{equation}
    P(k \mid v) = \frac{\sum_{p\in\mathcal{P}_k} A_{vp}}{\sum_{j=1}^{K}\sum_{p\in\mathcal{P}_j} A_{vp}}.
    \label{eq:supp_lifting_readout}
\end{equation}
Renormalization discards the mass on background and unlabeled patches, and a voxel without mass on instance patches receives a uniform distribution.
The readout uses only the attention computed during generation and the 2D masks; it requires no camera and no 3D labels.

\paragraph{Surface labels.}
The voxel probabilities are transferred to $50$k surface samples by trilinear interpolation over the occupied neighboring voxels, or taken from the nearest occupied voxel if there is none, and each sample is assigned the instance with the highest probability.

\paragraph{Metric.}
The generated and GT surfaces are each represented by $50$k samples drawn uniformly by area.
The symmetric surface mIoU compares every generated sample with the label of its nearest GT sample and every GT sample with the predicted label of its nearest generated sample,
which penalizes both mislabeled and missing surfaces; a sample whose nearest neighbor is farther than $0.05$ canonical units counts as unlabeled.
Instance IoUs are computed over both sample sets and averaged over the instances of a scene and then over the scenes.
Visible and hidden samples are separated by a depth test from the input camera on the respective mesh, and the semantic mIoU merges instances of the same category.

\paragraph{Projection.}
The projection baselines label the generated surface through a camera:
a surface sample visible from the camera takes the instance label of the mask pixel onto which it projects, and the other samples remain unlabeled.
Projection (GT camera) uses the ground-truth camera of the input image.
Projection (est.\ camera) uses no ground truth: since the scene frame differs from the camera frame only by a translation and a scale (\cref{sec:prelim}), only the field of view and the camera center are unknown;
the former is predicted by VGGT~\cite{wang2025vggt} from the input image, and the latter maximizes the IoU between the silhouette of the generated scene and the union of the 2D instance masks (Nelder--Mead, $16$ starting points).

\paragraph{Point-SAM prompts.}
We run the released Point-SAM checkpoint~\cite{zhou2024pointsam} on the $50$k surface samples; since the generated meshes are evaluated without texture, the samples are given a constant color.
All prompts are derived from our probabilities without any ground truth:
for each instance, up to $3$ positive points are selected by farthest-point sampling among its confident samples (highest probability at least $0.45$ and at least $0.15$ above the second highest), and confident samples of the other instances serve as negative points.
The Point-SAM row of \cref{tab:lifting} uses these point prompts only; Ours + Point-SAM additionally passes the per-instance logits $\log\frac{P}{1-P}$ of our probabilities as the dense mask prompt.
Each sample is assigned the instance with the highest positive logit, and samples without a positive logit keep our label.

\paragraph{Structure-stage variant.}
Ours (S, $16^3$) applies \cref{eq:supp_lifting_readout} to the cross-attention of the structure stage, taken from block 29 at the final denoising step on the dense $16^3$ grid, and interpolates trilinearly over all grid cells.
As shown in \cref{tab:supp_lifting_ss}, reading the geometry stage adds $2.4$ points (paired bootstrap over scenes, 95\% CI $[1.0, 4.0]$), and the gain carries over to the labels refined by Point-SAM.

\begin{table}[t]
    \centering
    \small
    \setlength{\tabcolsep}{3.5pt}
    \caption{
        \textbf{Structure-stage versus geometry-stage labels} on the 3D-FRONT test set, in the setting of \cref{tab:lifting} (symmetric surface mIoU in \%).
    }
    \label{tab:supp_lifting_ss}
    \resizebox{\linewidth}{!}{%
    \begin{tabular}{@{}lcccc@{}}
        \toprule
        \multirow{2}{*}{Method} & \multicolumn{3}{c}{Instance mIoU $\uparrow$} & Sem. mIoU $\uparrow$ \\
        \cmidrule(lr){2-4} \cmidrule(l){5-5}
        & All & Visible & Hidden & All \\
        \midrule
        Ours (S, $16^3$) & 73.91 & 74.17 & 73.61 & 76.63 \\
        Ours & 76.34 & 76.93 & 75.82 & 79.01 \\
        \midrule
        Ours (S, $16^3$) + Point-SAM & 75.73 & 76.12 & 75.41 & 78.84 \\
        Ours + Point-SAM & \textbf{78.23} & \textbf{78.78} & \textbf{77.81} & \textbf{81.31} \\
        \bottomrule
    \end{tabular}}
\end{table}

\subsection{Scene Editing and Physical Simulation}
\label{sec:supp_apps}

\begin{figure*}[tp]
    \centering
    \includegraphics[width=\textwidth]{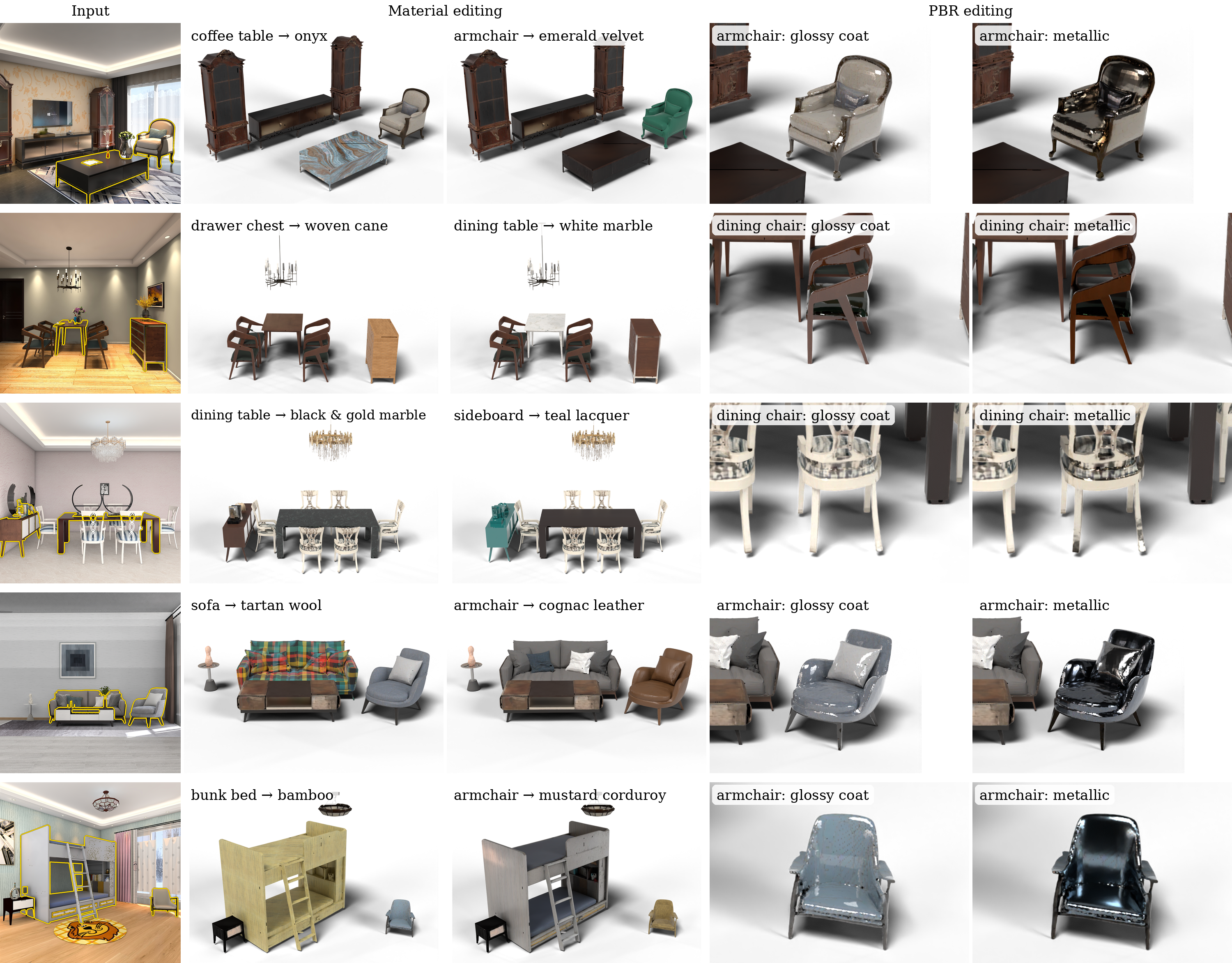}
    \caption{
        \textbf{Material and PBR editing} on the ten scenes (1/2).
        The input outlines the two objects of the material edits.
    }
    \label{fig:supp_apps_mat1}
\end{figure*}

\begin{figure*}[tp]
    \centering
    \includegraphics[width=\textwidth]{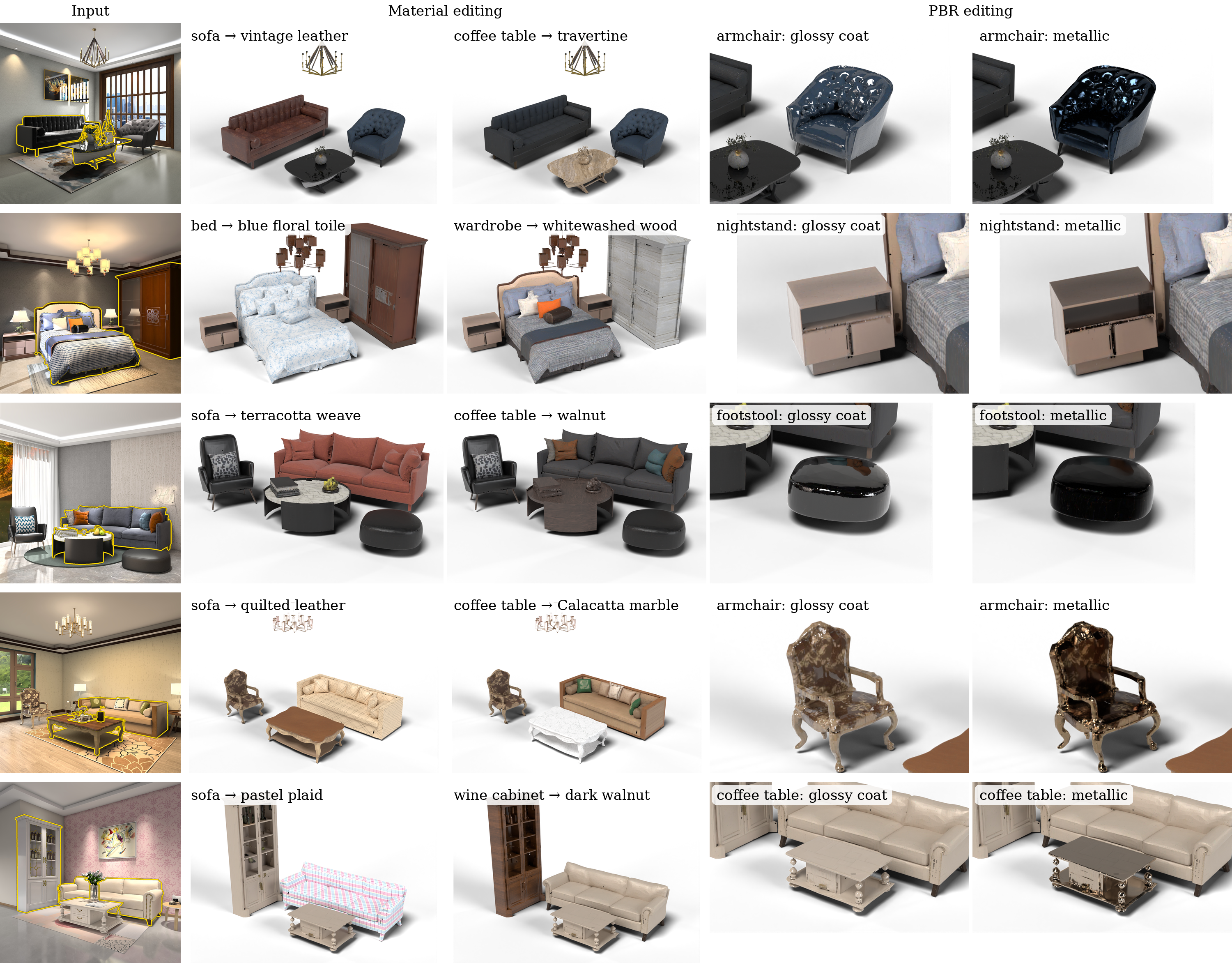}
    \caption{
        \textbf{Material and PBR editing} on the ten scenes (2/2).
    }
    \label{fig:supp_apps_mat2}
\end{figure*}

\begin{figure*}[tp]
    \centering
    \includegraphics[width=\textwidth]{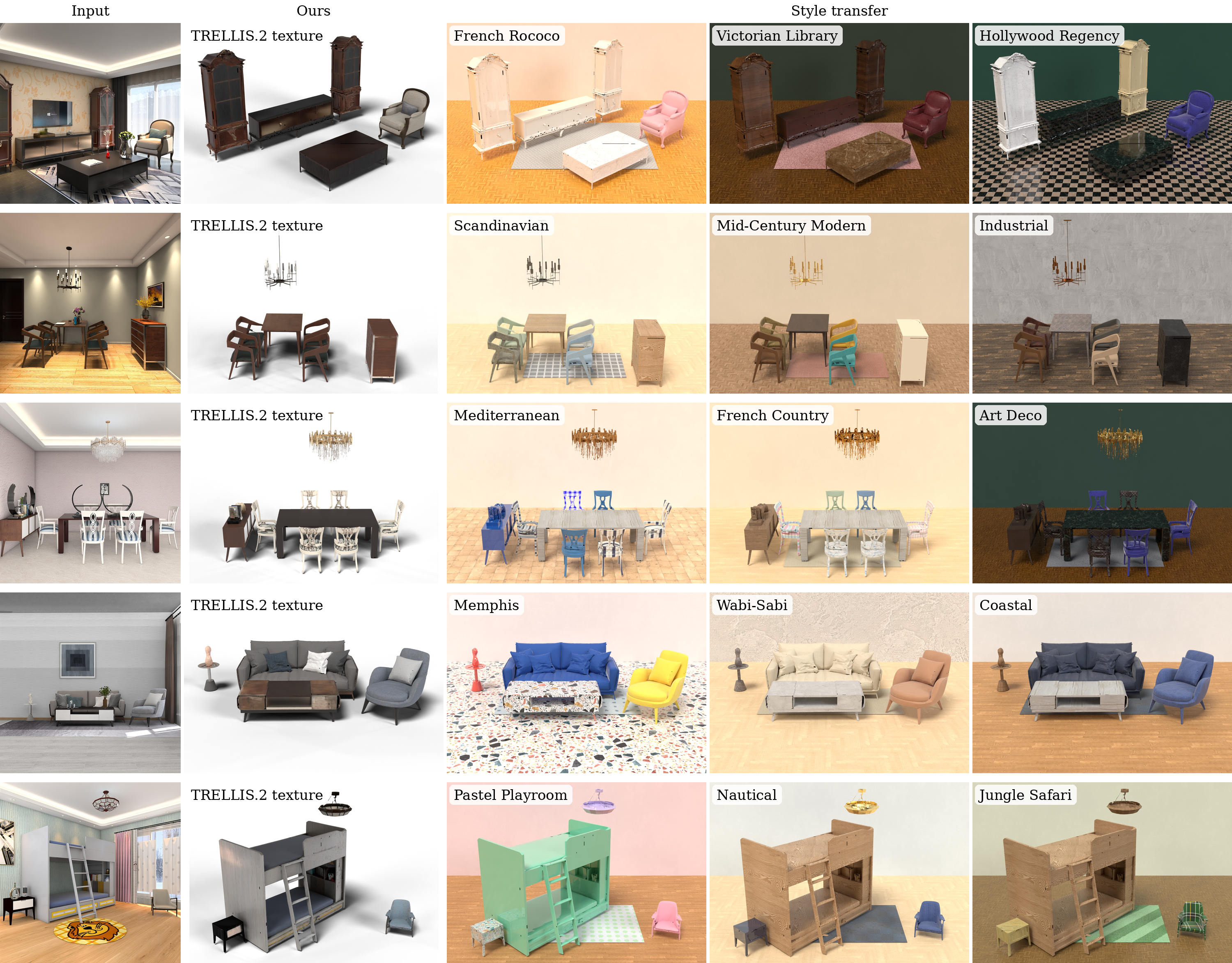}
    \caption{
        \textbf{Style transfer} (1/2): the unedited scene and three styles per scene.
    }
    \label{fig:supp_apps_style1}
\end{figure*}

\begin{figure*}[tp]
    \centering
    \includegraphics[width=\textwidth]{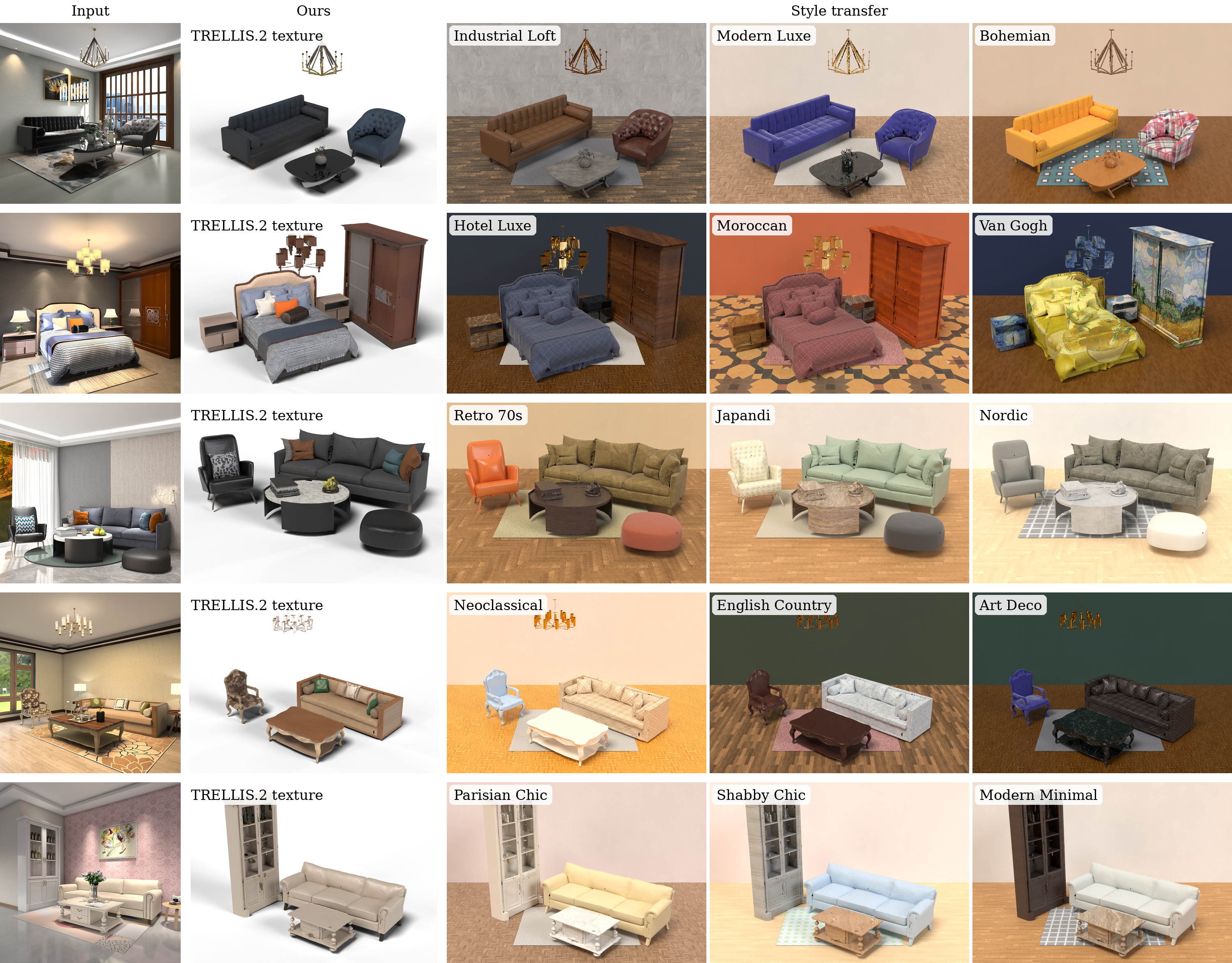}
    \caption{
        \textbf{Style transfer} (2/2).
    }
    \label{fig:supp_apps_style2}
\end{figure*}

\begin{figure*}[tp]
    \centering
    \includegraphics[width=\textwidth]{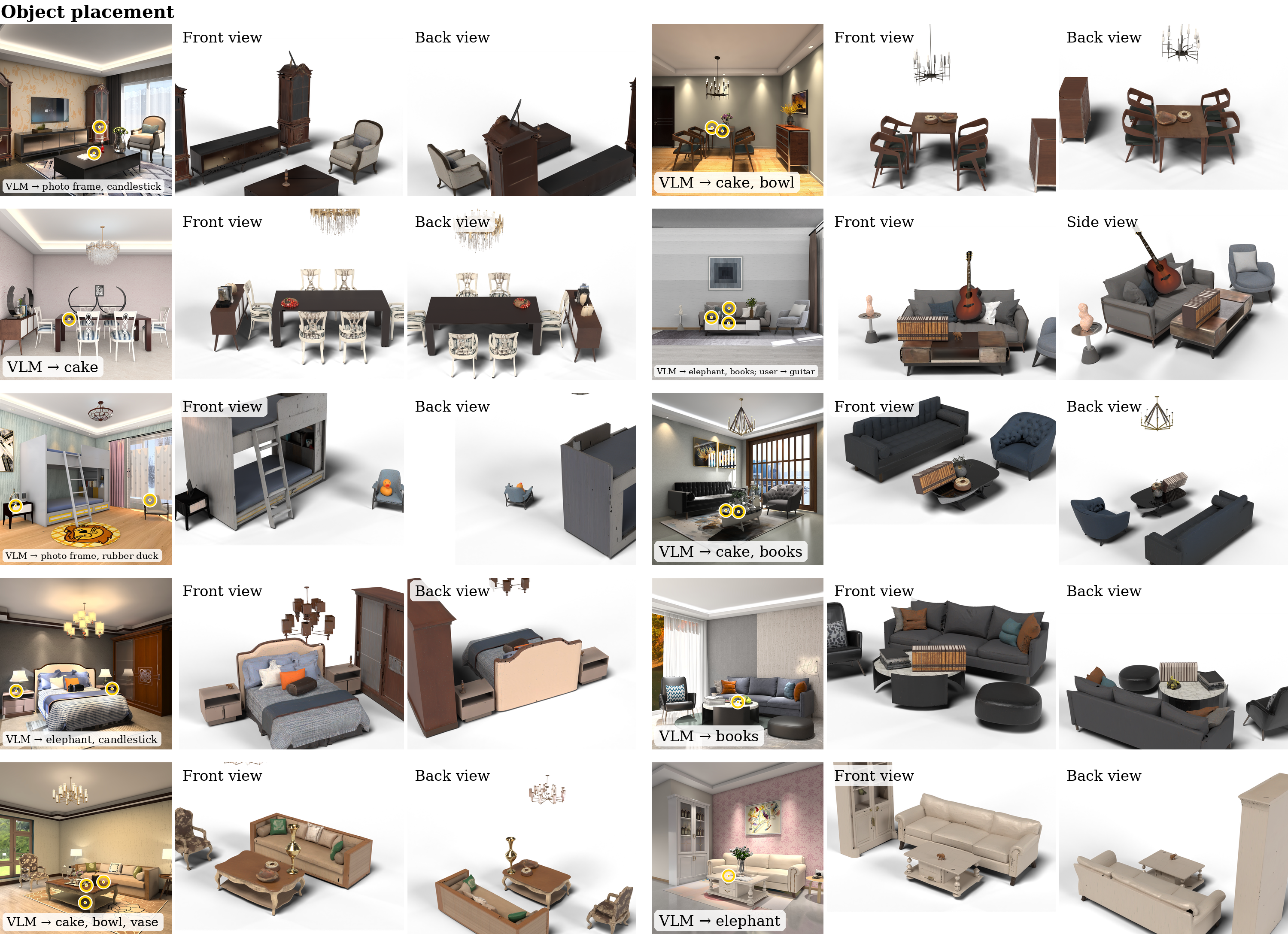}
    \caption{
        \textbf{Object placement} on the ten scenes: props chosen and positioned by the VLM (circles in the input), after settling.
    }
    \label{fig:supp_apps_place}
\end{figure*}

\begin{figure*}[t]
    \centering
    \includegraphics[width=\textwidth]{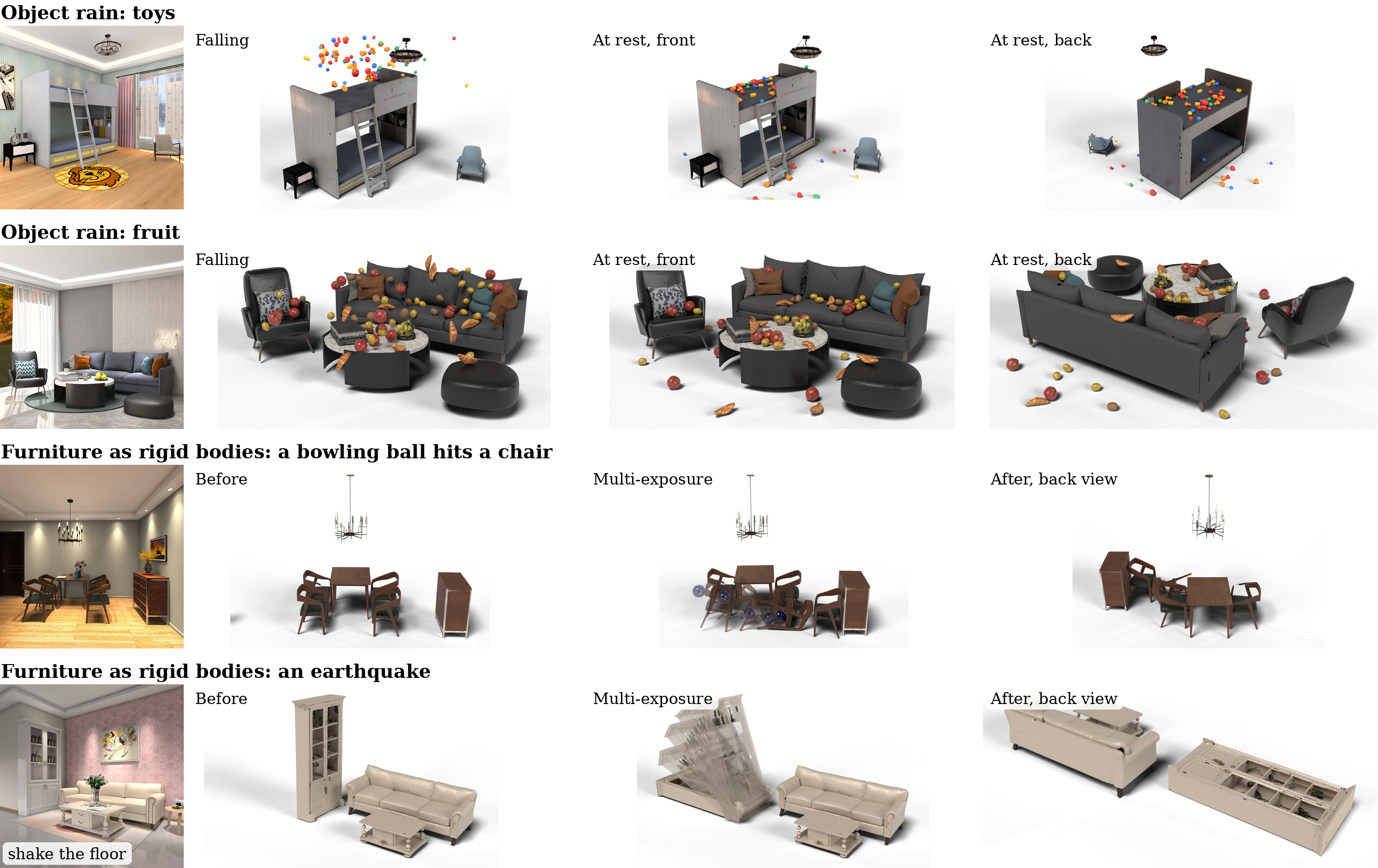}
    \caption{
        \textbf{More simulations} (1/2): object rain with toys and fruits, and the generated furniture as rigid bodies: a bowling ball knocks over a chair, and an earthquake topples the tall cabinet while the heavy sofa stays (translucent copies show the motion).
    }
    \label{fig:supp_apps_phys1}
\end{figure*}

\begin{figure*}[t]
    \centering
    \includegraphics[width=\textwidth]{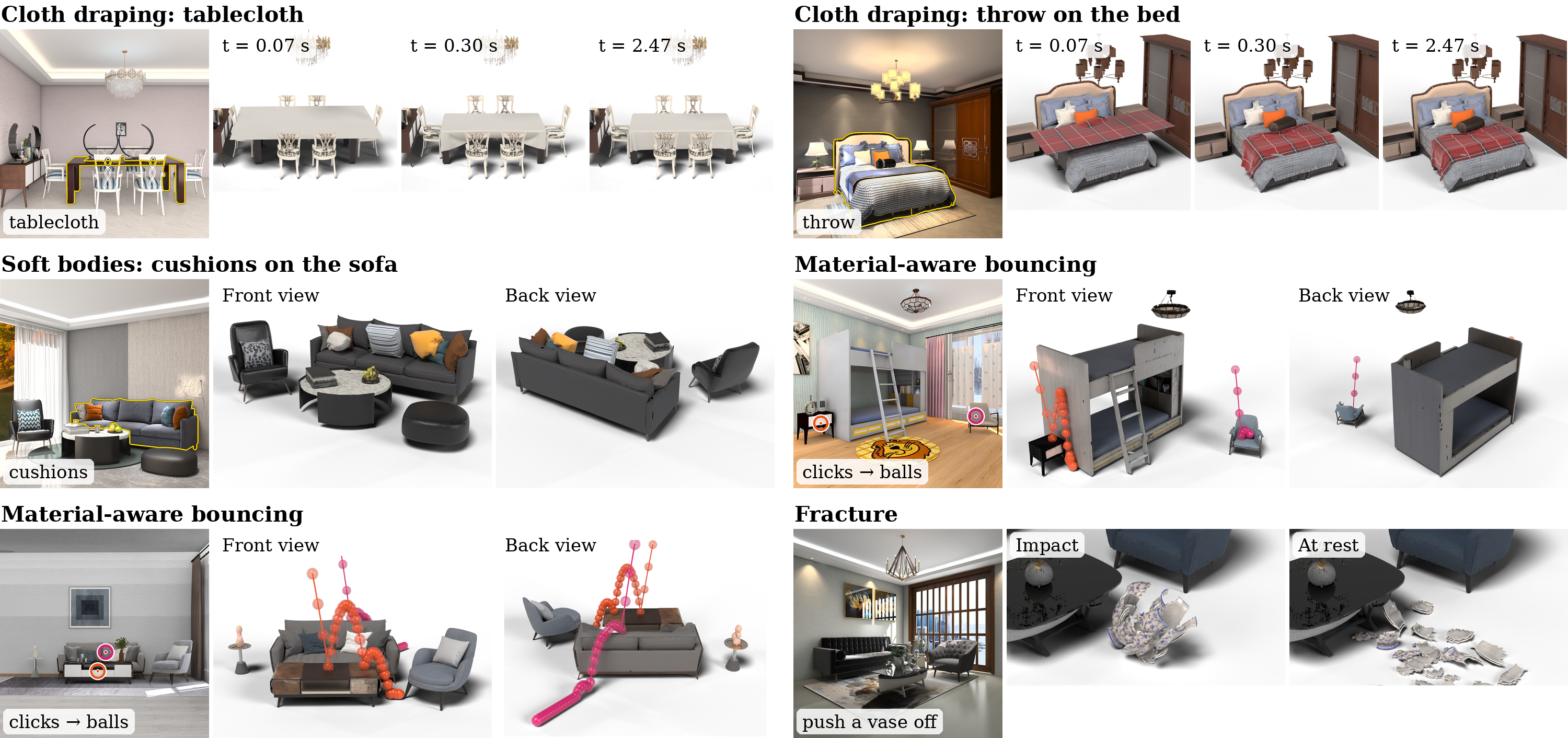}
    \caption{
        \textbf{More simulations} (2/2): cloth draping over time, soft cushions on a sofa, material-aware bouncing, and a vase pushed off the glass table that shatters on the floor.
    }
    \label{fig:supp_apps_phys2}
\end{figure*}

We describe the implementation of the applications of \cref{sec:applications} and show further results (\cref{fig:supp_apps_mat1,fig:supp_apps_mat2,fig:supp_apps_style1,fig:supp_apps_style2,fig:supp_apps_place,fig:supp_apps_phys1,fig:supp_apps_phys2}).

\paragraph{Scenes, labels, and appearance.}
We use ten scenes of the 3D-FRONT test set and fill small holes of the generated meshes with the hole filling of TRELLIS.2~\cite{xiang2026trellis2}.
Every face receives the instance label of Ours + Point-SAM (\cref{sec:lifting} and \cref{sec:supp_lifting});
the labels are made consistent with the connected components of the mesh, and small fragments take the label of the nearest face.
The unedited appearance is the PBR texture produced by the frozen material stage from the input image, which keeps the mesh faces and thus their labels.

\paragraph{Object recognition and physical parameters.}
Given the input image with one object outlined, Qwen3-VL-8B-Instruct~\cite{bai2025qwen3vl} returns the name of the object, its dominant material from a closed list, and its longest side in meters.
The VLM thereby infers the physical parameters of each object, \ie, the density, friction, and restitution of its recognized material (\cref{tab:supp_apps_physics}),
and the metric scale of a scene, \ie, the median ratio between the longest bounding-box side of an object and its estimated length.

\begin{table}[t]
    \centering
    \small
    \setlength{\tabcolsep}{3.2pt}
    \caption{
        \textbf{Physical parameters inferred by the VLM} for the materials of the objects in our scenes: effective density $\rho$ (kg/m$^3$, hollow furniture), Coulomb friction $\mu$, and restitution $e$.
    }
    \label{tab:supp_apps_physics}
    \begin{tabular}{@{}lccccccc@{}}
        \toprule
        & fabric & leather & wood & glass & metal & marble & stone \\
        \midrule
        $\rho$ & 150 & 250 & 600 & 2500 & 2000 & 2700 & 2500 \\
        $\mu$ & 0.80 & 0.60 & 0.45 & 0.25 & 0.35 & 0.30 & 0.45 \\
        $e$ & 0.10 & 0.20 & 0.45 & 0.60 & 0.50 & 0.55 & 0.50 \\
        \bottomrule
    \end{tabular}
\end{table}

\paragraph{Rendering and editing.}
We render with Blender Cycles under a studio environment map.
An edit applies to all faces of the selected object:
a material edit assigns a material from a library of $141$ PBR materials by box projection;
a PBR edit overrides the roughness, metalness, or clear coat and keeps the texture, as for the high-gloss lacquer of \cref{fig:apps_photo}b;
and switching on a lamp makes the bright parts of its texture emissive and adds a point light at its center.

\paragraph{Style transfer.}
For each scene, we design three styles that suit its type and original style, \eg, French Rococo, Victorian library, and Hollywood Regency for a classical living room, each with a set of allowed materials and a color palette.
Given the input image with numbered object outlines, the VLM assigns every object one material and one color, coordinated across the room.
In the Van Gogh style of \cref{fig:apps_photo}c, the VLM instead assigns every object one of three public-domain paintings by Vincent van Gogh.

\paragraph{Object placement.}
Given the input image with numbered object outlines and a catalogue of $60$ CC0 props with their real-world sizes, the VLM returns one to three props, each with the object it stands on and a point in the input image.
The point is lifted to the scene through the anchors:
the prop is placed at the pixel of the object's mask closest to the indicated point for which a vertical ray through its patch anchor (\cref{eq:anchor}) hits a flat, free spot on the object's top.
The prop is then dropped onto this spot and settles in PyBullet~\cite{coumans2016pybullet}, with the generated objects as static triangle meshes and the prop as a rigid compound of convex parts from CoACD~\cite{wei2022coacd}.
The guitar in \cref{fig:apps_photo}d, requested by the user, is placed in the same way and leans against the backrest of the sofa, which is found from the complete geometry of the sofa.

\paragraph{Physical simulation.}
All simulations use the metric scale above, simplified collision meshes of the generated objects, and the friction, restitution, and density inferred by the VLM (\cref{tab:supp_apps_physics}).
We simulate balls thrown at clicked points, where the restitution of a contact is the product of those of the two bodies;
cloth dropped onto a selected object and sized by its complete geometry, including the surfaces hidden in the input image;
soft cushions with internal pressure placed on a sofa;
toys or fruits released above the scene;
the generated furniture as rigid bodies, with mass given by the inferred density and the convex volume, under a shaking floor or a thrown bowling ball;
and a pre-fractured vase pushed off a table, which breaks into its pieces at its first contact with the floor.
Rigid bodies are simulated in PyBullet and cloth with the cloth solver of Blender.
For the robot of \cref{fig:apps_photo}g, a Franka Panda arm on a mobile base follows collision-free paths planned around the generated objects and pushes each chair, a rigid body as above, by its backrest until it touches the table.

\paragraph{Assets.}
The environment map, the props, and the texture sets are CC0 assets from Poly Haven and ambientCG,
except for the guitar, ``Classic Guitar'' by art\_r on Sketchfab (CC BY 4.0, obtained through Objaverse~\cite{deitke2023objaverse}),
and the paintings of the Van Gogh style, which are public-domain reproductions from Wikimedia Commons.
The robot is the Franka Panda model distributed with PyBullet (Apache 2.0 license).

\end{document}